\documentclass{article}

\PassOptionsToPackage{numbers,square,comma,sort}{natbib}

\usepackage[preprint]{neurips_2026}
\newcommand{\method}{PIVOT}
\newcommand{\gsep}{@{\hspace{4pt}\vrule\hspace{4pt}}}
\newcommand{\benchmark}{Ref2Stream}
\newcommand{\benchmarkLV}{LVBench-Ref2Stream}

\usepackage{xcolor}
\usepackage[most]{tcolorbox}
\usepackage{placeins}
\definecolor{trajbg}{RGB}{245,245,248}
\definecolor{trajrule}{RGB}{180,180,190}
\definecolor{toolcolor}{RGB}{20,90,160}
\definecolor{evidencecolor}{RGB}{30,110,60}
\definecolor{filtercolor}{RGB}{160,40,40}
\usepackage{eso-pic}

\lstdefinestyle{trajstyle}{
  basicstyle=\ttfamily\footnotesize,
  breaklines=true,
  breakatwhitespace=false,
  columns=fullflexible,
  keepspaces=true,
  showstringspaces=false,
  frame=none,
  backgroundcolor=\color{trajbg},
  xleftmargin=4pt,
  xrightmargin=4pt,
  aboveskip=4pt,
  belowskip=4pt,
}

\usepackage[utf8]{inputenc}
\usepackage[T1]{fontenc}
\usepackage{listings}
\usepackage{xcolor}
\usepackage{url}
\usepackage{booktabs}
\usepackage{amsfonts}
\usepackage{nicefrac}
\usepackage{microtype}
\usepackage{xcolor}
\usepackage{multirow}
\usepackage{graphicx}
\usepackage{adjustbox}
\usepackage{algorithm}
\usepackage{algpseudocode}

\newtcolorbox{trajbox}[1]{
  enhanced, breakable, colback=trajbg, colframe=trajrule,
  boxrule=0.3pt, arc=1pt, left=4pt, right=4pt, top=3pt, bottom=3pt,
  title=\footnotesize\textbf{#1}, fonttitle=\footnotesize,
  coltitle=black, colbacktitle=trajbg!80!white,
}

\definecolor{cvprblue}{rgb}{0.21,0.49,0.74}
\usepackage[pagebackref,breaklinks,colorlinks,citecolor=cvprblue]{hyperref}

\title{\method{}: A Unified Agentic Framework for \\ Streaming Long-Video Understanding}

\author{%
  \textbf{Qiushi Lyu$^{1}$ \quad
  Qianlan Yang$^{1}$ \quad
  Ziqi Pang$^{1}$ \quad
  Dongxu Li$^{2}$ \quad
  Wentao Wu$^{2}$} \\
  \textbf{Aleksei Timofeev$^{2}$ \quad
  Zhe Gan$^{2}$ \quad
  Yu-Xiong Wang$^{1}$ \quad
  Liang-Yan Gui$^{1}$} \\
  $^{1}$University of Illinois Urbana-Champaign \quad
  $^{2}$Apple \\
  \texttt{\{qlyu2,qianlan2,ziqip2,yxw,lgui\}@illinois.edu} \\
  \texttt{\{dongxu\_li,wentao\_wu,a\_timofeev,z\_gan\}@apple.com}
}

\begin{document}

\AddToShipoutPictureFG*{%
  \AtPageLowerLeft{%
    \raisebox{1.0cm}{%
      \makebox[\paperwidth][c]{%
        \footnotesize
        \parbox{0.92\textwidth}{\centering
          The Apple authors who worked on this paper did not download, access or use LVBench in connection with the efforts on this paper.
        }%
      }%
    }%
  }%
}

\maketitle

\begin{abstract}
Streaming long-video understanding is a realistic setting for always-on video assistants, where visual input arrives continuously and users may ask questions at arbitrary times. We study streaming long-video question understanding (QA) under a unified temporal formulation in which multiple questions are revealed over time and may concern the past, present, or future relative to their query times. The model receives no task-type labels and must operate under strict sequential access and bounded shared memory, deciding whether each active question is already answerable or should remain open for future evidence. This differs from prior streaming settings that often focus on short streams, prefix-answerable queries, separated temporal categories, or response timing without long-horizon shared memory. To evaluate this formulation, we propose \benchmark{} (\emph{Reference-to-Stream}), a general benchmark-conversion protocol that turns temporally grounded offline video QA benchmarks into streaming QA benchmarks. Instantiated on LVBench, \benchmark{} yields \benchmarkLV{}, which mixes past, present, and future questions under strict sequential access and evaluates both answer accuracy and answer latency. Existing streaming video methods typically improve efficiency or response timing through predefined compression, retrieval, or response policies, while offline video agents perform adaptive evidence gathering but assume access to the full video and target question. We introduce \method{} (\emph{\textbf{P}lanning over \textbf{I}ncremental \textbf{V}ideo \textbf{O}bservations for \textbf{T}imely Answering}), a unified agentic framework that incrementally updates bounded memory from the observed stream and uses a planner-controlled action loop to retrieve relevant memory, analyze current evidence, reflect on candidate answers, and decide whether to answer or defer. Our work suggests that agentic reasoning is a promising direction for building streaming long-video systems that can adaptively gather evidence and answer only when sufficient information has been observed. We release our code and benchmark at: \url{https://github.com/AlfredLyu/PIVOT}.
\end{abstract}

\section{Introduction}
\label{sec:intro}

Video understanding is increasingly moving from offline analysis toward online, streaming scenarios. In many real-world applications, such as surveillance, autonomous driving, augmented reality, robotics, and assistive systems, visual inputs arrive continuously over time and decisions must be made online. This differs fundamentally from conventional offline video understanding~\cite{lvbench,videoagent,videotree,deep_video_discovery}, where a model can inspect the entire video and answer questions after all frames have been observed. In a streaming setting, the model must process frames sequentially, maintain useful information from the past, and decide whether a question can be answered from the evidence observed so far.

\begin{figure*}[t]
  \centering
  \includegraphics[width=0.98\textwidth]{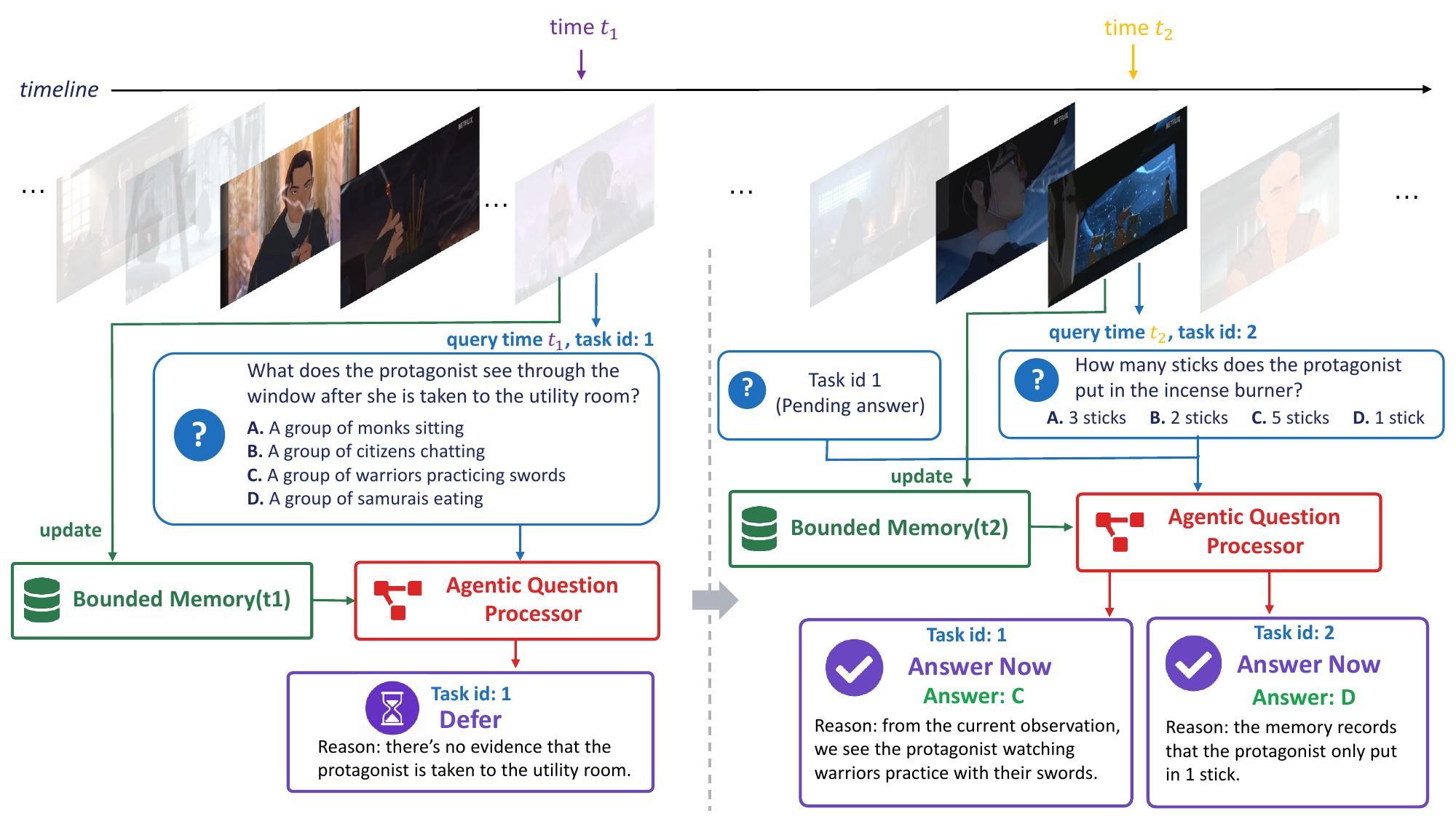}
  \caption{
  \textit{Overview of our streaming setting}. A video is observed as a continuous stream, while questions are revealed online at their query times. Questions may be past-, present-, or future-oriented with respect to their query time. The first question, asked at $t_1$, is future-oriented: its evidence has not appeared at its asking time, so the desired action is to defer until the relevant scene is observed at time $t_2$ and then answer. The second question, asked at $t_2$, is past-oriented: its evidence has already occurred (at previous highlighted frames), so the system should answer immediately. \method{} realizes this behavior by maintaining bounded memory for crucial visual details and using an agentic question processor to decide whether each active question should be answered now or deferred.
  }
  \vspace{-3mm}
  \label{fig:teaser}
\end{figure*}

Existing video understanding settings~\cite{lvbench,streamingbench,ovobench,videollm_online} only partially capture this streaming requirement. Offline long-video question answering (QA) benchmarks evaluate reasoning over extended temporal context, but they assume access to the full video and usually reveal the question after the video has been observed. Recent streaming benchmarks take a step toward this goal by posing questions at intermediate timestamps and evaluating temporally situated capabilities, such as recalling past events, understanding ongoing visual content, or waiting for future evidence~\cite{streamingbench,ovobench}. However, these settings often emphasize only a subset of the streaming problem: some focus on questions answerable from the observed prefix, some separate past-, present-, and future-oriented queries into task-specific categories, and some study response timing without requiring multiple long-video questions to share a bounded streaming memory. As a result, they do not fully test whether a model can handle long video streams where multiple questions arrive over time, share a bounded memory, and require reasoning over past memory, current perception, and future evidence under the same protocol.

In this work, we study \emph{streaming long-video understanding} in a more systematic way. As illustrated in Figure~\ref{fig:teaser}, this setting reflects realistic always-on video assistants, where visual input arrives continuously, users may ask questions at arbitrary times, and the system must answer using only what it has observed and remembered so far. Our setting is designed around three key requirements. First, we consider a \emph{unified temporal setting}: questions may be about the past, present, or future relative to their query time, and the model is not given the question type. Thus, the model cannot rely on oracle routing that tells it whether a question should be answered immediately or held open for future evidence. Instead, it must determine from the observed stream whether the question is already answerable or whether answering now would be premature. Second, we impose a \emph{bounded shared memory constraint}: since the video stream can be long and multiple questions may arrive over time, the model cannot store all past frames or optimize memory only for known questions. It must maintain a compact, query-agnostic memory that can support future queries as well as currently active ones. Third, we focus on \emph{long videos}, where questions can depend on evidence that appears far apart in time. This makes the setting substantially different from short streaming clips and places stronger demands on memory, retrieval, and answer timing. Our contribution lies in the joint setting rather than any individual ingredient: hiding temporal-type labels makes type inference part of the task, while bounded shared memory requires retaining evidence before future questions are known.

To evaluate this formulation, we propose \benchmark{}, a representative benchmark-conversion protocol for transforming temporally grounded offline video QA benchmarks into streaming QA benchmarks. And we instantiate \benchmark{} on LVBench~\cite{lvbench}, an offline long-video understanding benchmark with reference time intervals, resulting in \benchmarkLV{}. \benchmarkLV{} mixes past, present, and future questions under the same streaming protocol, enabling evaluation of both answer accuracy and answer latency under strict sequential access and bounded memory.

This setting also exposes limitations of existing modeling approaches. Prior streaming video methods typically address online processing through memory compression, KV-cache retrieval, token pruning, response-state prediction, or readiness-aware objectives~\cite{videollm_online,flash_vstream,rekv,infinipotv,streammem,dispider,timechat_online,streamo,streamready}. These methods improve efficiency or response timing, but they typically rely on predefined compression, retrieval, or response policies rather than question-specific planning over evolving evidence. In contrast, recent video agents show that Large Language Model planners can iteratively gather evidence, use tools, and decide when enough information has been collected for offline long-video understanding~\cite{videoagent,videotree,vca,mr_video,videodeepresearch,deep_video_discovery}. However, directly applying offline agents to streaming videos is not possible, because they typically assume access to the full video and the target question before inference.

Therefore, as illustrated in Figure~\ref{fig:teaser}, we introduce \method{} (\emph{\textbf{P}lanning over \textbf{I}ncremental \textbf{V}ideo \textbf{O}bservations for \textbf{T}imely Answering}), a unified agentic framework for streaming long-video understanding. \method{} incrementally processes the observed video stream and separates streaming memory maintenance from question-specific reasoning. As new visual observations arrive, it updates a bounded memory using only the observed content; for each active question, a planner-controlled action loop retrieves relevant memory, analyzes current evidence, reflects on candidate answers, and decides whether to answer or defer. By making evidence gathering and answer timing planner-controlled decisions, \method{} handles past, present, and future questions within the same framework without task-type labels.

\textbf{Our contributions} are as follows:
(1) We formulate streaming long-video understanding as a unified temporal setting where models must handle past, present, and future questions without task-type labels, under strict sequential access and bounded shared memory.
(2) We propose \benchmark{} and instantiate it on LVBench to construct \benchmarkLV{}, a streaming long-video QA benchmark with query-time and answer-time annotations for evaluating answer accuracy and answer latency.
(3) We introduce \method{}, a modular agentic framework in which a planner coordinates memory retrieval, question analysis, reflection, and answer/defer decisions over bounded streaming memory.

\section{Related Work}

\paragraph{Streaming video understanding and benchmarks.}
Streaming video understanding requires models to process frames sequentially, retain useful history, and respond online. Prior methods improve different aspects of this pipeline: VideoLLM-online~\cite{videollm_online} converts offline temporal annotations into streaming dialogue; Flash-VStream~\cite{flash_vstream}, ReKV~\cite{rekv}, StreamMem~\cite{streammem}, InfiniPot-V~\cite{infinipotv}, and StreamForest~\cite{streamforest} study efficient streaming memory through dual-process designs, KV-cache retrieval/compression, or event-level memory; and Dispider~\cite{dispider}, TimeChat-Online~\cite{timechat_online}, Streamo~\cite{streamo}, and StreamReady~\cite{streamready} focus on interaction efficiency and response timing. Recent benchmarks such as StreamingBench~\cite{streamingbench} and OVO-Bench~\cite{ovobench} further evaluate temporally situated online video understanding, including backward tracing, real-time perception, and forward responding. However, existing methods and benchmarks typically emphasize short streams, prefix-answerable queries, separate temporal categories, memory efficiency, or response timing. More specifically, OVO-Bench~\cite{ovobench} separates temporal modes into task groups, StreamingBench~\cite{streamingbench} uses full-prefix evaluation for non-Proactive-Output tasks, and VideoLLM-online~\cite{videollm_online} uses type-specific query templates. StreamReady~\cite{streamready} studies proactive answer readiness rather than unified past/present/future QA. In contrast, our setting evaluates long-video streams with multiple questions revealed over time, requiring unified past, present, and future reasoning without task-type labels under strict sequential access and bounded shared memory.

\paragraph{Video agents.}
Recent video agents use Large Language Models as planners to selectively gather evidence for long-video understanding. VideoAgent~\cite{videoagent} formulates video question answering (QA) as an iterative state-action-observation process, VideoTree~\cite{videotree} builds query-adaptive hierarchical representations, and later systems such as VCA~\cite{vca}, MR. Video~\cite{mr_video}, VideoDeepResearch~\cite{videodeepresearch}, and Deep Video Discovery~\cite{deep_video_discovery} extend agentic exploration with search, memory, and tool use. These methods show the value of adaptive evidence gathering, but they are mainly designed for offline inference, where the full video and target question are available before reasoning. This assumption breaks in streaming scenarios, where future frames and future questions are unavailable. Our work instead studies streaming video agents that update memory online, operate within a bounded memory budget, and decide when sufficient evidence has appeared to answer.

\section{Problem Formulation}
\label{sec:problem}

\paragraph{Task definition.}

We consider a video stream $V = \{f_1, f_2, \dots, f_T\}$, where frames arrive sequentially over time. Let $Q = \{q_1, q_2, \dots, q_n\}$ denote the set of questions associated with the video. During inference, questions are revealed online: each question $q_i$ becomes available only at its query time $t_i$ during the video stream. For each question, the model must produce an answer $a_i$ and an answer time $t_i^a$, indicating when it commits to the answer.

The task is subject to two constraints. First, under the \emph{streaming constraint}, the model processes frames in temporal order and cannot revisit past frames. At time $t$, it can only use the current input and its internal memory state $M_t$. Second, under the \emph{memory constraint}, the model maintains a bounded memory state with a fixed budget $C$, i.e., $\forall t, |M_t| \leq C$. Thus, the model must decide what information to retain, compress, or discard as the stream evolves.

Each question has a ground-truth answer time $g_i$, defined as the earliest timestep no earlier than $t_i$ at which the question becomes answerable from the observed stream. This induces three temporal question types: \textbf{Past questions} refer to evidence that appeared before the query time; if the relevant information is preserved in memory, the question is answerable immediately, so $g_i=t_i$. \textbf{Present questions} depend on current or very recent observations and are also answerable at query time, so $g_i=t_i$. \textbf{Future questions} require evidence that has not yet appeared when the question is asked; the model must defer answering until sufficient evidence becomes available, so $g_i>t_i$. We use accuracy and answer latency to evaluate the performance on our setting, with metric definitions provided in Appendix~\ref{app:metrics}.

\paragraph{Key setting properties.}

Our formulation differs from both offline video QA and many existing streaming video settings. Compared with offline video understanding, the model cannot access the full video or dynamically inspect arbitrary temporal segments. Compared with prior streaming settings~\cite{flash_vstream, infinipotv, dispider,videollm_online,ovobench,streamingbench} that often focus on short videos, single-query evaluation, or only past/current questions, our setting considers long video streams, bounded shared memory, multiple questions revealed over time, and unified past, present, and future questions without task-type labels.

A central property of our setting is its \emph{unified temporal protocol}. Past, present, and future questions are mixed under the same streaming protocol, and the model is not given the question type during inference. Therefore, it cannot rely on oracle routing, such as always retrieving memory for past questions, answering from the current observation for present questions, or automatically deferring future questions. Instead, for each active question, the model must infer from the observed stream and its memory whether the question is answerable now or should be deferred.

Another important property is the \emph{multi-question streaming setting}. Unlike standard video QA settings that consider a single question per video, we assume that multiple questions may arrive at different times over the same video stream. These questions remain active until answered. Since future questions are not known when earlier frames are processed, the memory cannot be optimized only for currently active questions. It must preserve question-agnostic information about the stream while also supporting question-specific evidence retrieval for active queries.

These properties introduce several key challenges: (1) \textbf{Strict sequential access:} the model must process frames in temporal order and cannot revisit past frames or inspect future frames; (2) \textbf{Bounded shared memory:} questions may depend on distant past events, but all questions must share a fixed-size memory state; (3) \textbf{Answer timing under partial observability:} for each active question, the model must decide whether the observed evidence is sufficient to answer or whether it should wait for future frames; (4) \textbf{Unified multi-question reasoning:} past, present, and future questions are handled under the same protocol, and the model must answer them without oracle task-type labels.

Overall, this setting turns long-video QA from an offline full-video inference problem into an online decision problem over memory, evidence, and answer timing.

\section{Benchmark Construction}
\label{sec:benchmark}

The key to constructing a streaming QA benchmark is identifying when the visual evidence for each question appears. Given such evidence timing, an offline QA example can be converted into different streaming scenarios by placing the query before, at, or after the evidence. We therefore propose \benchmark{} (\emph{Reference-to-Stream}), a general benchmark-conversion protocol that transforms temporally grounded offline video QA examples into streaming QA instances. \benchmark{} uses reference time intervals from offline video understanding benchmarks as proxies for evidence intervals, and assigns each converted question a query time $t$ and a ground-truth answer time $g$.

\benchmark{} can be applied to any offline video understanding benchmark with reference time annotations. Specifically, we assume each source example consists of a video $V$, a question $q$, answer candidates, a ground-truth answer $a$, and a reference time interval $[l,r]$ indicating where the supporting visual evidence appears. Let $T$ denote the video length. The protocol preserves the original question, answer candidates, and ground-truth answer whenever possible, and generates streaming instances by changing only the temporal placement of the query. 

Given a source example with reference interval $[l,r]$, \benchmark{} instantiates the three temporal question types as follows. For \textbf{past} questions, we sample $t \sim \mathcal{U}([r,T])$ and set $g=t$, since the evidence has already appeared when the question is asked and the question should be answerable immediately if the relevant information has been preserved in memory. For \textbf{present} questions, which are only constructed for point-like annotations ($l=r$), we set $t=g=l$, so the question is asked when the relevant evidence appears. For \textbf{future} questions, we sample $t \sim \mathcal{U}([0,r])$ and set $g=r$, treating the end of the reference interval as the time when the visual evidence is fully observed.

We instantiate \benchmark{} on LVBench~\cite{lvbench}, an offline long-video understanding benchmark with reference time intervals, resulting in \benchmarkLV{}. LVBench is well suited for this instantiation because its long videos stress long-horizon memory and its reference intervals provide the temporal evidence needed by \benchmark{}. After filtering examples that are not suitable for our streaming setting, we retain 977 source QA examples. Temporal variants derived from the same source QA share the same question, answer candidates, and ground-truth answer. Evaluating multiple such variants in one stream can introduce dependence, since answering or tracking one variant may influence another through shared memory. To avoid this potential cross-variant information leakage, we randomly select exactly one available temporal variant for each retained source QA before inference: past, present, or future for point-like reference time annotations, and past or future otherwise. The selected variants and their query times are fixed across methods and ablations. Questions are pooled by video and revealed only at their assigned query times, without temporal-type labels. Details of LVBench preprocessing, filtering rules, and temporal-variant selection are provided in Appendix~\ref{app:benchmark_details}.

\section{\method{}: A Unified Agentic Framework for Streaming Long-Video Question Answering}
\label{sec:method}

\begin{figure*}[t]
  \centering
  \includegraphics[width=0.98\textwidth]{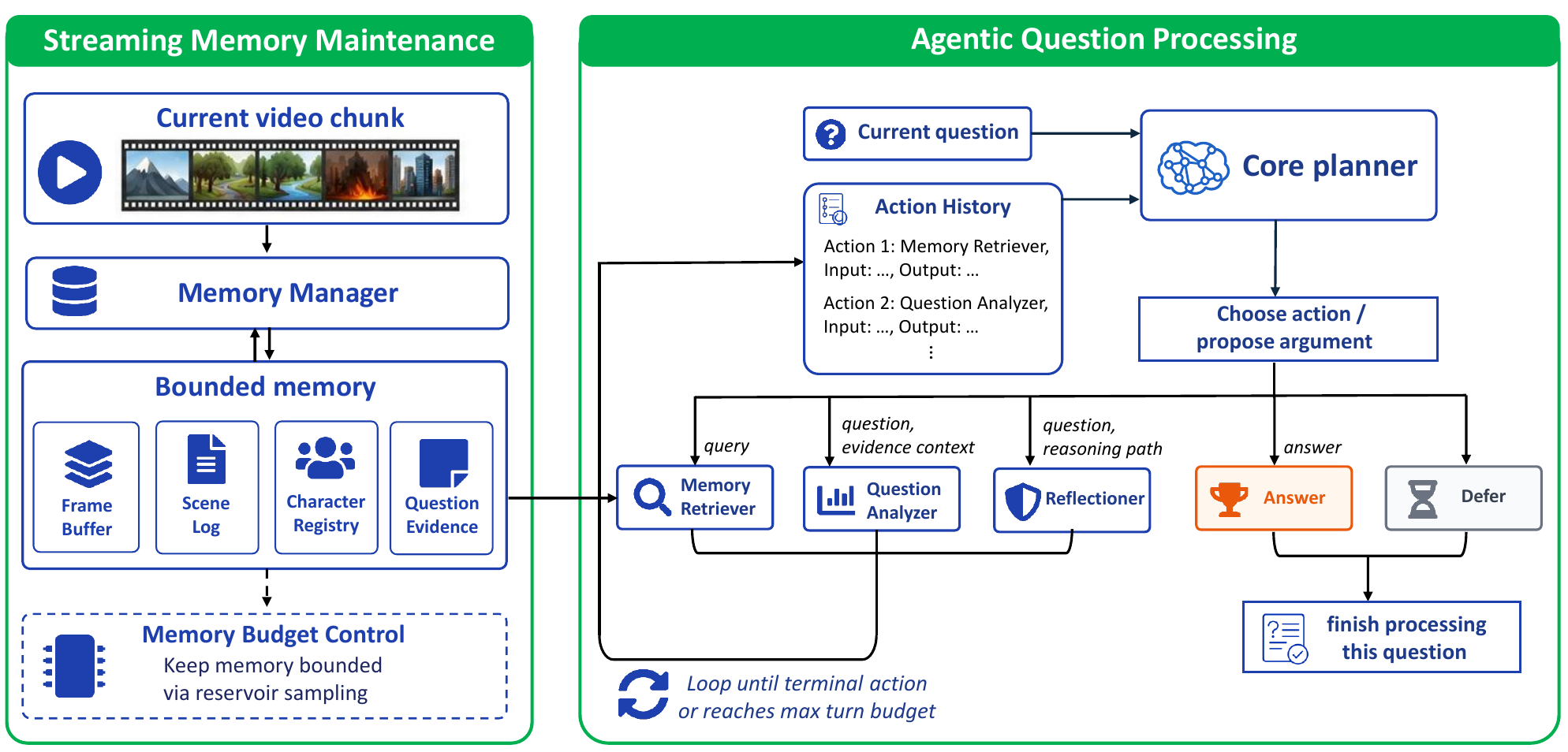}
  \vspace{-2mm}
  \caption{
  \textit{Overview of \method{}}. \method{} processes a long video stream in short chunks and separates online inference into two stages: streaming memory maintenance and agentic question processing. For each incoming chunk, a memory manager updates a bounded structured memory consisting of a frame buffer, scene log, character registry, and question-specific evidence notes, while memory budget control keeps the retained context compact. For each active question, a core planner then runs an action loop over a small set of tools: it can retrieve relevant memory, analyze the current chunk together with retrieved evidence, reflect on candidate answers, and decide whether to answer immediately or defer the question to future chunks. This design allows \method{} to handle past, present, and future questions under the same streaming protocol without task-type labels.
  }
  \vspace{-4mm}
  \label{fig:method}
\end{figure*}

Figure~\ref{fig:method} provides an overview of \method{}. Designed for the unified setting in Section~\ref{sec:problem}, \method{} is a modular streaming video agent that separates online video processing into two stages: \emph{streaming memory maintenance} and \emph{agentic question processing}. As the video stream unfolds, \method{} incrementally updates a bounded structured memory from observed visual content; for each active question, a planner then coordinates memory retrieval, question analysis, reflection, and answer/defer decisions.

Since streaming video understanding imposes strict temporal access constraints, \method{} must process the video in order without revisiting arbitrary past frames or accessing future frames. In practice, we use short consecutive chunks as the basic processing unit. Chunk-level processing is more suitable than frame-level processing because many visual semantics are defined over local temporal context: actions, interactions, motion cues, event boundaries, and state changes often cannot be reliably inferred from isolated frames. Thus, processing videos chunk by chunk preserves short-term scene dynamics while still respecting the streaming constraint.

Formally, let $C_k$ denote the $k$-th incoming video chunk, $\mathcal{M}_k$ denote the memory state after processing $C_k$, and $\mathcal{Q}_k$ denote the set of active unanswered questions when processing chunk $k$. At each chunk, \method{} performs two stages: (1) \textbf{Streaming Memory Maintenance}, which updates the bounded structured memory $\mathcal{M}_{k-1} \rightarrow \mathcal{M}_k$ using the current chunk $C_k$; and (2) \textbf{Agentic Question Processing}, where for each $q_i \in \mathcal{Q}_k$, a core planner decides a sequence of actions to gather evidence, verify candidate answers, and either finalize an answer or defer the question.

This decomposition is important in the streaming setting. Memory maintenance must be performed before observing future frames or future questions, while question processing selectively uses the maintained memory to handle past, present, and future questions without task-type labels.

\subsection{Streaming Memory Maintenance}
\label{sec:memory}

\paragraph{Memory state.}
We maintain a bounded structured memory with four components: a transient frame buffer, a scene log, a character registry, and question-specific evidence notes.

The \emph{frame buffer} is used to support chunk-level processing under strict streaming constraints. Since frames arrive one by one, the system must temporarily store the frames within the current chunk before summarizing them into memory. The \emph{scene log} is an ordered list of text captions, where each entry is generated at one memory-update step. Each caption records the salient visual content observed in that update, including actions, interactions, temporal order, state changes, on-screen text, and other important visual details. The \emph{character registry} stores persistent identity information about recurring characters. Each entry records stable visual cues, such as appearance, clothing, role, and distinguishing attributes. Its main purpose is to maintain a consistent naming space for the scene log: when a new character appears, the memory manager assigns a stable tag, and when the same character reappears, the system reuses or updates the corresponding registry entry. This helps later memory retrieval and question analysis connect events involving the same character across long videos. The \emph{question evidence} stores compact notes for active questions. Unlike the scene log, which is shared across questions, question evidence is query-specific and records observations that may support answering this specific question.

\paragraph{Chunk-level memory update.}
As frames arrive, they are appended to the frame buffer. Once the buffer reaches the chunk size, or the video ends, the memory manager performs one memory-update step before any question-specific reasoning is performed. To reduce information loss at chunk boundaries, the visible window for chunk $C_k$ contains the current chunk frames and, for $k>1$, a small number of trailing frames retained from $C_{k-1}$. For the first chunk, no overlap is used.

Given this visible window, the memory manager produces one new scene-log entry, updates the character registry if new or recurring characters appear, and updates evidence notes for currently active questions when the visible window contains relevant information. The current chunk frames remain available during question processing for the same chunk. After processing chunk $C_k$, the system discards the raw frames in the buffer except for the tail frames used as overlap context for the next update. This overlap provides only local boundary context and does not allow arbitrary access to older frames.

\paragraph{Memory budget control.}
As defined in Section~\ref{sec:problem}, the memory state must remain bounded throughout streaming. The transient frame buffer is naturally bounded by the chunk and overlap sizes. For other parts of the memory, \method{} uses a token-budgeted reservoir sampling strategy to retain a diverse subset of scene-log and character-registry entries, while keeping question-evidence notes compact for active questions. Implementation details are provided in Appendix~\ref{app:memory_budget}.

\subsection{Agentic Question Processing}

After memory is updated, each active question is processed independently by a core planner. We formulate this stage as an agentic decision process: instead of directly generating an answer in a single forward pass, the planner interacts with a compact action space to gather evidence, verify candidate answers, and decide whether the question is answerable at the current time.

At each step, the planner observes the current question and the action history, including inputs and outputs from previous tool calls, and selects an action from $\mathcal{A}=\{\texttt{retrieve}, \texttt{analyze}, \texttt{reflect}, \texttt{answer}, \texttt{defer}\}$. The actions \texttt{retrieve}, \texttt{analyze}, and \texttt{reflect} are tool calls for evidence retrieval, visual-text reasoning, and answer verification, respectively. The actions \texttt{answer} and \texttt{defer} are terminal decisions: the former commits a final answer to the question and records the current time as the answer time, while the latter keeps the question active for future chunks.

This design allows the planner to adapt its reasoning path to different temporal question types. A past question may require retrieving historical evidence from memory, a present question may rely mainly on the current chunk, and a future question may need to be deferred until relevant evidence appears. Importantly, the planner is not given the question type and must infer whether to retrieve, analyze, verify, answer, or wait based on the available evidence. Detailed descriptions of the action inputs, outputs, and tool prompts are provided in Appendix~\ref{app:agentic_actions}.

\section{Experiments}
\label{sec:experiments}

We evaluate \method{} on \benchmarkLV{}, our streaming long-video understanding benchmark described in Section~\ref{sec:benchmark}. Our experiments are designed to answer three questions: (1) how existing open-source MLLMs, closed-source MLLMs, and prior streaming video methods perform under our strict streaming long-video setting; (2) whether planner-guided agentic reasoning improves answer accuracy and latency; and (3) which components of the proposed framework contribute most to the final performance. We further evaluate \method{} on existing streaming video understanding benchmarks to study its generalization ability in Section~\ref{sec:existing_benchmarks}, with full results provided in Appendix~\ref{app:existing_benchmarks}.

\vspace{-1mm}
\subsection{Experimental Setup}

\vspace{-2mm}
\paragraph{Benchmark.}
Our main experiments are conducted on \benchmarkLV{} for streaming long-video understanding. Each video is processed sequentially, and questions are revealed only at their query times. We use the fixed one-variant-per-source-QA protocol described in Section~\ref{sec:benchmark} to avoid potential information leakage between temporal variants of the same source QA. The model does not receive task-type labels and must decide whether to answer or defer each active question based only on the observed stream and maintained memory. For the main experiments, we sample videos at 0.5 FPS and process the videos in 16 frames per chunk.

\vspace{-2mm}
\paragraph{Metrics.} We report answer accuracy and answer latency to evaluate answer correctness and response delay, respectively. Accuracy is our primary metric and measures multiple-choice correctness across all questions; unanswered questions are counted as incorrect. Latency measures the nonnegative delay after the annotated answerable time, in seconds on the video timeline; early responses receive zero latency. We report overall results and type-specific results for past, present, and future questions. Detailed metric definitions are provided in Appendix~\ref{app:metrics}. We additionally report Answer Readiness Score (ARS) following StreamReady~\cite{streamready} in Appendix~\ref{app:ars}.

\vspace{-2mm}
\paragraph{Backbone model.}
Unless otherwise specified, all modules of our framework use \texttt{Gemini-3.1-Flash-Lite-Preview} as the underlying multimodal reasoning model.

\vspace{-2mm}
\paragraph{Memory budget.}
Unless otherwise specified, all methods are evaluated under a fixed 50K token-equivalent memory budget. Prior streaming memory work often reports 50K-token Full-KV settings as a reference point and evaluates compressed memories under smaller KV budgets~\cite{infinipotv,streammem}. In our setting, this budget counts all retained streaming context. For \method{}, the transient frame buffer stores only the current chunk and a short overlap window, so its cost is included but remains small and does not grow with video length. We estimate text token usage for text $x$ with heuristic: $\mathrm{tokens}(x)\approx |x|/4$, and estimate frame cost using the measured visual-token usage per sampled frame. The 50K budget is shared by all questions in a video, not allocated per question. Retrieved context is a view of already-counted memory; temporary planner histories and tool outputs are accounted for in API usage rather than counted as retained streaming memory. Sensitivity analyses of the memory budget and chunk size are reported in Appendix~\ref{app:sensitivity}.

\subsection{Baselines}

We compare our method with two families of baselines: generic multimodal LLMs adapted to our streaming protocol, and prior streaming video understanding methods. 

\vspace{-2mm}
\paragraph{Generic MLLMs with visual-context wrappers.}
We adapt offline MLLMs to our streaming protocol with bounded visual-context buffers, where each model receives only retained observed frames and must either answer or defer without future-frame, future-question, or task-type access. We evaluate open-source models with FIFO buffers and closed-source/API models with FIFO and reservoir buffers under the same 50K token-equivalent budget, details are in Appendix~\ref{app:mllm_wrappers}.

\vspace{-2mm}
\paragraph{Prior streaming video methods.}
We compare with prior streaming video understanding methods that are compatible with our answer/defer evaluation, including Dispider~\cite{dispider} and TimeChat-Online~\cite{timechat_online}. We exclude VideoLLM-online~\cite{videollm_online} from this comparison because it mainly targets streaming dialogue and assistant-style responses rather than multiple-choice video QA.

\subsection{Main Results}

\begin{table*}[t]
\centering
\caption{Main results on \benchmarkLV{}. We report accuracy and latency overall and for each temporal question type, and overall ARS. \method{} achieves the best overall accuracy and latency, while FIFO and reservoir visual buffers reveal a trade-off between recent evidence and long-term retention. Higher accuracy and ARS and lower latency are better.}
\label{tab:main_results}
\small
\setlength{\tabcolsep}{3.2pt}
\begin{tabular}{@{}lccccccccc@{}}
\toprule
Method 
& \multicolumn{3}{c}{Overall} 
& \multicolumn{2}{c}{Past} 
& \multicolumn{2}{c}{Present} 
& \multicolumn{2}{c}{Future} \\
\cmidrule(lr){2-4} \cmidrule(lr){5-6} \cmidrule(lr){7-8} \cmidrule(l){9-10}
& Acc. $\uparrow$ & Lat. $\downarrow$ & ARS $\uparrow$ 
& Acc. $\uparrow$ & Lat. $\downarrow$ 
& Acc. $\uparrow$ & Lat. $\downarrow$ 
& Acc. $\uparrow$ & Lat. $\downarrow$ \\
\midrule
\multicolumn{10}{@{}l}{\emph{Generic MLLMs with FIFO visual-context wrapper}} \\
\texttt{Qwen2.5-VL-7B-Instruct}~\cite{qwen25vl} & 26.7 & 136.2 & 0.128 & 24.1 & 233.4 & 38.1 & 186.8 & 27.7 & 35.7 \\
\texttt{LLaVA-OneVision-7B}~\cite{llavaonevision} & 34.2 & 122.9 & 0.323 & 32.3 & 208.2 & 57.1 & 176.9 & 32.9 & 34.1 \\
\texttt{InternVL-8B}~\cite{internvl} & 33.3 & 127.7 & 0.247 & 25.2 & 217.8 & 52.4 & 196.4 & 38.5 & 33.5 \\
\texttt{Gemini-3.1-flash-lite}~\cite{gemini} & 44.8 & 97.2 & 0.461 & 31.4 & 181.4 & 79.4 & 42.9 & \textbf{53.2} & 27.4 \\
\texttt{GPT-4o}~\cite{gpt4o} & 46.7 & 89.6 & 0.484 & 36.1 & 178.7 & 77.8 & \textbf{31.3} & 52.8 & 19.8 \\
\midrule
\multicolumn{10}{@{}l}{\emph{Generic MLLMs with reservoir visual-context wrapper}} \\
\texttt{Gemini-3.1-flash-lite}~\cite{gemini} & 44.1 & 85.3 & 0.472 & 41.4 & 83.6 & 54.0 & 116.4 & 45.5 & 82.4 \\
\texttt{GPT-4o}~\cite{gpt4o} & 46.0 & 89.8 & 0.471 & 44.5 & 98.4 & 57.1 & 101.6 & 45.9 & 79.7 \\
\midrule
\multicolumn{10}{@{}l}{\emph{Prior streaming video methods}} \\
\texttt{Dispider}~\cite{dispider} & 32.8 & 45.6 & 0.318 & 32.3 & 71.9 & 42.9 & 72.4 & 31.8 & \textbf{11.9} \\
\texttt{TimeChat-Online}~\cite{timechat_online} & 23.5 & 40.8 & 0.447 & 24.6 & \textbf{62.4} & 42.9 & 51.5 & 19.9 & 18.2 \\
\midrule
\textbf{\method{} (Ours)} & \textbf{56.6} & \textbf{37.6} & \textbf{0.574} & \textbf{56.9} & 66.0 & \textbf{81.0} & 36.3 & 53.0 & 12.2 \\
\bottomrule
\end{tabular}
\vspace{-4mm}
\end{table*}

Table~\ref{tab:main_results} compares \method{} with generic MLLM baselines and prior streaming video methods on \benchmarkLV{}. It shows that \method{} achieves the best overall performance on \benchmarkLV{}. It obtains the highest overall accuracy of $56.6$ and the lowest overall latency of $37.6$ seconds. Compared with the strongest direct MLLM baseline, \texttt{GPT-4o} with FIFO visual context, \method{} improves overall accuracy by $9.9$ points while reducing latency by $52.0$ seconds. Compared with prior streaming video methods, \method{} also improves both overall accuracy and overall latency. These results suggest that \method{} is effective for streaming long-video understanding under bounded memory.

The evaluated closed-source MLLMs are substantially stronger than open-source MLLMs under the same streaming wrapper. With FIFO visual context, Gemini and \texttt{GPT-4o} achieve $44.8\%$ and $46.7\%$ overall accuracy, while open-source MLLMs range from $26.7\%$ to $34.2\%$. This gap suggests that stronger multimodal reasoning helps in our setting, although a strong backbone alone does not recover \method{}'s performance.

The results highlight a trade-off between recent-frame retention and long-term memory. FIFO buffers preserve current visual context and therefore perform well on present and future questions, but they evict earlier evidence and suffer on past questions. Reservoir buffering improves historical coverage, increasing past accuracy from $31.4\%$ to $41.4\%$ for Gemini and from $36.1\%$ to $44.5\%$ for \texttt{GPT-4o}, but reduces present/future accuracy and increases latency on those questions. \method{} addresses this raw-frame retention trade-off by combining bounded structured memory with agentic question processing. It stores scene descriptions, character identities, and question-specific evidence, while a planner decides whether to retrieve memory, analyze the current chunk, reflect, answer, or defer. This yields the highest past and present accuracy of $56.9\%$ and $81.0\%$, respectively, while retaining competitive future accuracy of $53.0\%$, compared with $53.2\%$ for Gemini FIFO. These results suggest that streaming long-video QA benefits from adaptive reasoning over both memory and current observations.

Table~\ref{tab:main_results} also reports ARS. Among the compared methods, \method{} achieves the highest accuracy ($56.6\%$) and ARS ($0.574$). Compared with \texttt{GPT-4o} with FIFO visual context, the strongest baseline on both metrics, \method{} improves accuracy by $9.9$ percentage points and ARS by $0.090$. Compared with the same-backbone Gemini FIFO baseline, \method{} improves accuracy by $11.8$ percentage points and ARS by $0.113$.

\vspace{-1mm}
\subsection{Ablation Study}
\vspace{-1mm}

We ablate the major components of our framework to understand their contributions. All ablations use the same streaming protocol, backbone model, frame sampling, and memory budget. The ablations use the same fixed one-variant-per-source-QA evaluation set as the main results.

We consider the following ablations:

(1) \textbf{w/o structured memory:} replace the structured memory with a single plain-text buffer that is truncated from the front when it exceeds the memory budget;

(2) \textbf{w/o modular question processing:} keeps the structured memory, but collapses memory update and question handling into a single chunk-level model call. The model receives the previous memory, the current chunk, and all active questions, and directly outputs the updated memory together with answer/defer decisions;

(3) \textbf{w/o planner:} keep the modular architecture, but replace planner-guided control with a fixed workflow that retrieves memory, analyzes the question, and then answers or defers, without reflection;

\vspace{-2mm}
\paragraph{Analysis.} 

\begin{table*}[t]
\centering
\caption{Ablation study on the evaluation set of \benchmarkLV{}. Removing any component reduces overall accuracy, showing that structured memory, modular question processing, and planner-guided control all contribute. Removing the planner lowers overall latency but sacrifices accuracy, while removing modular question processing causes the largest accuracy drop.}
\label{tab:ablation}
\small
\setlength{\tabcolsep}{3.2pt}
\begin{tabular}{@{}lcccccccc@{}}
\toprule
\multirow{2}{*}{Method} 
& \multicolumn{2}{c}{Overall} 
& \multicolumn{2}{c}{Past} 
& \multicolumn{2}{c}{Present} 
& \multicolumn{2}{c}{Future} \\
\cmidrule(lr){2-3} \cmidrule(lr){4-5} \cmidrule(lr){6-7} \cmidrule(l){8-9}
& Acc. $\uparrow$ & Lat. $\downarrow$ 
& Acc. $\uparrow$ & Lat. $\downarrow$ 
& Acc. $\uparrow$ & Lat. $\downarrow$ 
& Acc. $\uparrow$ & Lat. $\downarrow$ \\
\midrule
\method{} & \textbf{56.6} & 37.6 & \textbf{56.9} & 66.0 & \textbf{81.0} & 36.3 & \textbf{53.0} & \textbf{12.2} \\
\quad w/o Planner & 53.0 & \textbf{36.8} & 54.0 & \textbf{63.3} & 77.8 & \textbf{35.9} & 48.7 & 13.1 \\
\quad w/o Modular Question Processing & 48.7 & 44.1 & 53.5 & 72.9 & 79.4 & 40.8 & 39.8 & 16.9 \\
\quad w/o Structured Memory & 50.2 & 70.9 & 47.6 & 134.7 & 76.2 & 64.4 & 49.1 & 16.6 \\
\bottomrule
\end{tabular}
\vspace{-4mm}
\end{table*}

Table~\ref{tab:ablation} shows that all three components contribute to streaming long-video QA. Removing any component reduces accuracy, with the largest overall drop of $7.9$ percentage points caused by removing modular question processing. The drop is particularly large for future questions, whose accuracy falls from $53.0\%$ to $39.8\%$. This suggests that separating streaming memory maintenance from agentic question processing is important for repeatedly assessing whether the necessary evidence has appeared. Replacing structured memory with a plain-text buffer reduces overall accuracy from $56.6\%$ to $50.2\%$ and increases latency from $37.6$ to $70.9$ seconds. The effect is especially pronounced for past questions: accuracy drops from $56.9\%$ to $47.6\%$, while latency increases from $66.0$ to $134.7$ seconds. These results indicate that the scene log, character registry, and question-evidence notes help preserve and retrieve long-range evidence.

The \textbf{w/o planner} variant has slightly lower overall latency than the full model ($36.8$ versus $37.6$ seconds), but this comes at the cost of $3.6$ accuracy points ($53.0\%$ versus $56.6\%$). This comparison evaluates the planner-controlled reasoning loop, including adaptive action selection and reflection, as a whole rather than isolating adaptive planning alone. Overall, the ablation results show that modular question processing provides the largest gain, structured memory improves long-range evidence retention, and the full planner-controlled reasoning loop further improves accuracy over the fixed workflow.

\subsection{Contributions of Memory and Agentic Processing}
\label{sec:oasis}

PIVOT combines structured streaming memory with agentic question processing. Comparing the full system with simple FIFO or reservoir frame buffers changes both how evidence is retained and how it is used, and therefore does not distinguish their contributions to performance. Beyond the component ablations in Table~\ref{tab:ablation}, we study whether stronger memory alone can account for PIVOT's gains, whether agentic processing remains beneficial with stronger memory, and whether the two can be combined for further improvement. We therefore additionally follow OASIS~\cite{oasis}, a recent strong hierarchical event-memory framework for streaming video reasoning, and construct an OASIS-style non-agentic memory baseline and a PIVOT + OASIS Memory variant.

\paragraph{OASIS Memory Baseline.} The memory comprises a high-fidelity short window, a lower-resolution medium-term buffer, and a bounded multi-resolution Event Forest. Each incoming chunk produces an event node containing its temporal interval, text summary, semantic embedding, and sampled keyframes. Semantically coherent adjacent nodes are greedily merged into higher-level events. Text summaries, stored keyframes, and frame buffers are included in the bounded-memory setting. At each chunk, the raw question is embedded to retrieve relevant, nonredundant event nodes. Retrieval is performed exactly once, followed by one fixed answer/defer model call for each active question. This control uses neither PIVOT's planner nor OASIS's model-controlled two-phase retrieval/refinement gate, allowing us to examine stronger memory without a planner-controlled tool loop. It is an adaptation of OASIS's memory design, not an evaluation of its complete reasoning system.

\paragraph{PIVOT + OASIS Memory.} We replace PIVOT's text-based structured memory with this hierarchical visual-semantic memory while retaining its modular per-question processing and planner-guided tool loop. Comparing this variant with the OASIS Memory Baseline examines agentic processing with the same memory design; comparing it with PIVOT examines the benefit of stronger memory while retaining the question-processing architecture.

\paragraph{Evaluation setup.} We evaluate all five configurations on a common subset containing 25\% of the videos in LVBench-Ref2Stream, using the same Gemini backbone, 50K token-equivalent memory budget, and fixed one-variant-per-source-QA protocol. All configurations use identical videos, selected temporal variants, and query times. Table~\ref{tab:oasis-memory} reports overall accuracy on this subset.

\begin{table}[htbp]
\centering
\small
\caption{Memory and agentic-processing comparisons on a common 25\% video subset of \benchmarkLV{}. Higher accuracy is better.}
\label{tab:oasis-memory}
\begin{tabular}{lrr}
\toprule
Method & Acc. (\%) $\uparrow$ \\
\midrule
FIFO Baseline & 44.7 \\
PIVOT w/o Modular Question Processing & 49.9 \\
OASIS Memory Baseline & 53.5 \\
PIVOT & 59.9 \\
PIVOT + OASIS Memory & \textbf{61.8} \\
\bottomrule
\end{tabular}
\end{table}

The results in Table~\ref{tab:oasis-memory} support three complementary conclusions:

\paragraph{Memory quality matters.} Among the non-agentic controls, accuracy increases from FIFO (44.7\%) to PIVOT w/o Modular Question Processing (49.9\%) and the OASIS Memory Baseline (53.5\%). These results support the importance of memory design even without planner-guided processing and provide a stronger memory-centered reference than a simple frame buffer.

\paragraph{Agentic processing contributes beyond memory quality.} With PIVOT's agentic question processing, the full system improves over PIVOT w/o Modular Question Processing by 10.0 accuracy points (59.9\% vs. 49.9\%). With the OASIS-style memory design, PIVOT + OASIS Memory improves over the fixed-workflow OASIS Memory Baseline by 8.3 points (61.8\% vs. 53.5\%). PIVOT also outperforms the OASIS Memory Baseline by 6.4 points despite using its lighter text-based memory. Together, these comparisons support the contribution of modular per-question processing and adaptive control beyond memory quality alone.

\paragraph{Memory and agentic processing are complementary.} Retaining PIVOT's question-processing architecture while replacing its memory with the OASIS-style backend improves accuracy from 59.9\% to 61.8\%. Thus, PIVOT is not tied to one memory construction: stronger memory enhances its performance rather than making agentic processing unnecessary.

\subsection{Temporal Annotations and Early Responses}
\label{sec:timing-analysis}

Ref2Stream derives its timing annotations from LVBench~\cite{lvbench}, where a reference interval identifies evidence supporting an offline QA pair. Such annotations need not enumerate every valid occurrence of the supporting evidence. When relevant evidence appears multiple times but only a later occurrence is annotated, the inherited ready time can be later than when the question first becomes answerable from the observed stream. An answer based on earlier valid evidence can therefore be classified as ``early'' relative to the annotation.

To assess the inherited annotations, we manually audited 50 randomly sampled instances against their videos, and found that 46/50 (92\%) were correct. All four observed discrepancies were traceable to the source LVBench annotations: two reference intervals were directly incorrect in the original LVBench benchmark, while the other two marked only a later occurrence of repeated evidence. The latter cases are not necessarily errors for offline QA, where one sufficient evidence interval may be adequate, but it is non-exhaustive for streaming conversion because \benchmark{} must estimate the earliest answerable time. If all valid occurrences had been annotated, the earlier occurrence would define the ready time.

To complement this annotation-level analysis, we further examine how
often PIVOT answers before the annotated ready time and how accurate
these responses are. Table~\ref{tab:early-responses} reports the Future question timing breakdown. The early group is 41.5 accuracy points less accurate than the group answering at or after the annotated ready time, exposing the risk of premature commitment. Correct early responses may also be possible when a source interval omits an earlier valid occurrence.

\begin{table}[htbp]
\centering
\small
\caption{PIVOT's response timing on Future questions. ``Early'' is defined relative to the annotated ready time inherited from LVBench. Shares are computed over all Future questions, whereas accuracy is computed within each answered group.}
\label{tab:early-responses}
\begin{tabular}{lrr}
\toprule
Answer timing & Share (\%) & Accuracy (\%) \\
\midrule
Before annotated ready time & 67.1 & 40.6 \\
At or after annotated ready time & 31.4 & 82.1 \\
Not answered & 1.5 & -- \\
\bottomrule
\end{tabular}
\end{table}

\subsection{Evaluation on Existing Streaming Benchmarks}
\label{sec:existing_benchmarks}

We further evaluate \method{} on two existing streaming video benchmarks, StreamingBench~\cite{streamingbench} and OVO-Bench~\cite{ovobench}. These benchmarks use different task definitions and evaluation protocols from \benchmarkLV{}, so we treat them as additional generalization studies. For \method{}, we follow a streaming inference protocol: the model processes video inputs sequentially, maintains bounded memory, and does not access future frames or future questions during inference.

\begin{table}[htbp]
\centering
\small
\caption{Overall scores on existing streaming benchmarks for \method{} and prior online/streaming methods. Higher is better. ``--'' denotes an unreported overall score.}
\label{tab:existing_benchmarks_summary}
\begin{tabular}{@{}lcc@{}}
\toprule
Method & StreamingBench $\uparrow$ & OVO-Bench $\uparrow$ \\
\midrule
Flash-VStream & 24.0 & 33.6 \\
VideoLLM-online & 32.5 & -- \\
Dispider & 53.1 & 41.8 \\
TimeChat-Online & 58.0 & 46.7 \\
\midrule
\textbf{\method{}} & \textbf{66.2} & \textbf{61.9} \\
\bottomrule
\end{tabular}
\end{table}

Table~\ref{tab:existing_benchmarks_summary} summarizes the overall results. \method{} achieves the highest overall scores among the compared online/streaming video methods: $66.2$ on StreamingBench and $61.9$ on OVO-Bench, exceeding TimeChat-Online by $8.2$ and $15.2$ points, respectively.
These results suggest that the proposed framework generalizes beyond \benchmarkLV{} to existing streaming video benchmarks. Full task-level results and comparisons with offline reference models are provided in Appendix~\ref{app:existing_benchmarks}.

\subsection{Compute Resources}
\label{sec:compute_resources}

All experiments are inference-only, with no training or fine-tuning. We profile the complete \method{} pipeline, including streaming memory maintenance and all question-processing calls. Under the profiled configuration, each video requires an average of $491.2$ API calls at an API  cost of \$$2.26$. The mean ratio of video duration to wall-clock processing time is $3.19\times$, computed per video and then averaged. For $32$-second chunks, the median and 90th-percentile wall-clock processing times are $7.39$ and $19.95$ seconds, respectively, and $96.7\%$ of chunks finish within $32$ seconds. These measurements support average-throughput real-time feasibility. And detailed API usage and timing statistics are provided in Appendix~\ref{app:compute}.

\section{Limitations and Future Work}

This work has several limitations. First, our computational profiling supports average-throughput real-time feasibility, but does not establish a hard per-chunk latency guarantee. Second, \method{} processes videos chunk by chunk. While chunk-level processing preserves local temporal context for actions, interactions, and motion cues, it also introduces chunk-induced latency because memory update and question processing are performed only after a chunk has been accumulated. Third, the memory in \method{} is primarily text-based. Although textual memory is compact and easy to retrieve, it may discard fine-grained visual details. Future work could incorporate visual memory, such as selected keyframes or visual embeddings, to better preserve important visual evidence over long streams.

\vspace{-1mm}
\section{Conclusion}
\vspace{-1mm}
We introduce \method{}, a unified agentic framework for streaming long-video understanding under strict sequential access and bounded shared memory. We also propose \benchmark{} and instantiate it on LVBench to construct \benchmarkLV{}, which evaluates past, present, and future questions with both answer accuracy and latency. Experiments show that structured memory, modular question processing, and planner-guided control all contribute to improved streaming long-video understanding, suggesting that this problem should be viewed not only as memory compression, but also as online agentic decision-making over evolving evidence.

\section*{Acknowledgments and Disclosures}

\paragraph{Funding and Computational Resources.}
This work was supported in part by the Apple AIML Academic Research Program, NSF Grants 2106825 and 2519216, the DARPA Young Faculty Award, ONR Grant N00014-26-1-2099, and NIFA Award 2020-67021-32799. This work used computational resources, including API credits from the Google Gemini Academic Program, the NCSA Delta and DeltaAI supercomputers under allocations CIS230012, CIS230013, CIS240133, and CIS240387 from the Advanced Cyberinfrastructure Coordination Ecosystem: Services \& Support (ACCESS) program, and Amazon Web Services (AWS), Microsoft Azure, and the OpenAI API through the National Artificial Intelligence Research Resource (NAIRR) Pilot.

\paragraph{Competing Interests.}
The authors declare no additional competing financial interests beyond the affiliations disclosed in this paper.

\bibliographystyle{plainnat}
\bibliography{references}

\newpage
\appendix

\section{Broader Impacts}
\label{app:broader_impacts}

This work studies streaming long-video understanding, where models process visual inputs over time and answer questions when sufficient evidence has been observed. The potential positive impact is that such systems could support useful real-world applications, including assistive video agents, long-video search, robotics, augmented-reality assistants, and monitoring systems that help users understand ongoing events without requiring full offline video review. By emphasizing bounded memory, answer timing, and deferral when evidence is insufficient, our formulation also encourages streaming video systems to reason more carefully about when they should answer rather than always responding immediately.

At the same time, streaming video understanding also raises important societal risks. Since visual inputs may arrive continuously, systems built for this setting could be misused for surveillance, tracking, or profiling people without appropriate consent. Even when used for benign purposes, models may store or summarize sensitive visual information, including personal appearance, activities, locations, or interactions. Incorrect answers or premature responses may also cause harm if such systems are used in safety-critical or high-stakes settings, such as security monitoring, healthcare, autonomous systems, or workplace decision making. In addition, performance may vary across environments, visual conditions, cultures, and demographic groups, potentially leading to uneven reliability.

Our work is intended as a research benchmark and method for studying streaming long-video understanding, not as a ready-to-deploy surveillance or decision-making system. Deployments of this type of technology should include strong safeguards, such as consent and notice for recorded subjects, strict access control, privacy-preserving memory policies, data minimization, limits on retention of raw video or identity information, human oversight for high-stakes decisions, and auditing for bias and failure cases. Future work should further study privacy-preserving streaming memory, safer answer/deferral calibration, and evaluation protocols that explicitly measure fairness, privacy leakage, and misuse risks.

\section{Additional Details}
\label{app:details}

\subsection{Metric Definitions}
\label{app:metrics}

We evaluate models with answer accuracy and answer latency.

\paragraph{Answer accuracy.}
Answer accuracy measures the correctness of the predicted multiple-choice answer across all questions. Unanswered questions are counted as incorrect.

\paragraph{Answer latency.}
Answer latency measures the delay between when a question becomes answerable and when the model commits to an answer.

Let $\mathcal{I}_{\mathrm{ans}}$ denote the set of indices of questions answered by the model, regardless of answer correctness. We compute
\[
\mathrm{Latency}
=
\frac{1}{|\mathcal{I}_{\mathrm{ans}}|}
\sum_{i\in\mathcal{I}_{\mathrm{ans}}}
\max(0,t_i^a-g_i),
\]
where $g_i$ is the annotated answerable time and $t_i^a$ is the model's answer time, both measured in seconds on the video timeline. Type-specific latency is computed over the answered questions of the corresponding temporal type.

We only penalize \emph{late responses}. This design accounts for the fact that ground-truth answer time annotations may be imprecise in practice: an early correct answer can indicate that sufficient evidence appears earlier than the annotated reference time. Therefore, early answers receive zero latency penalty, while answer correctness is still evaluated by answer accuracy. Unanswered questions are excluded from both the latency sum and
its denominator, but are counted as incorrect for answer accuracy. We additionally report Answer Readiness Score (ARS) in Appendix~\ref{app:ars}.

\subsection{\benchmarkLV{} Details}
\label{app:benchmark_details}

We instantiate \benchmark{} on LVBench~\cite{lvbench}, an offline long-video understanding benchmark with reference time annotations. LVBench contains 103 videos and 1,549 question-answer pairs, with an average video duration of 4,101 seconds. Its long video duration makes it suitable for evaluating long-horizon memory under streaming constraints, while its reference time intervals provide the temporal evidence needed to construct query-time and answer-time annotated streaming QA instances.

Before applying \benchmark{}, we filter LVBench examples that are not suitable for our streaming setting. First, we remove questions that explicitly require absolute timestamp prediction or contain absolute timestamps in the question. In our streaming setting, the model should reason from the current stream state rather than rely on offline access to the complete video timeline. Second, we remove summarization questions, since they often require holistic access to a large portion of the video and do not naturally correspond to a localized answer time. For the same reason, we also remove examples whose reference interval covers more than $80\%$ of the full video duration.

After filtering, we retain 977 source QA examples. For each retained source QA, we randomly select exactly one available temporal variant before inference: past, present, or future for point-like reference intervals, and past or future otherwise. The selected variants and their query times are fixed across methods and ablations. During evaluation, questions are pooled by video and revealed only at their assigned query times. The model receives no task-type labels, and unanswered questions remain active until the model commits an answer or the video ends. Thus, each source QA appears only once in a video stream, while multiple distinct questions share the same bounded memory.

\subsection{Generic MLLM Streaming Adaptation}
\label{app:mllm_wrappers}

Most general-purpose multimodal LLMs are designed for offline image or video understanding and do not natively maintain persistent streaming memory. We therefore adapt them to our setting with simple visual-context wrappers. At each chunk, the wrapper maintains a fixed-size buffer of observed frames under the same 50K token-equivalent memory budget. For each active question, the model receives the buffered frames, the question, and the answer candidates, and must output either an answer option or defer. If the model defers, the question remains active and is queried again at later chunks. This wrapper ensures that the model never accesses future frames, future questions, or task-type labels.

We consider two buffer update policies. The default policy is a \emph{FIFO} buffer, which keeps the most recently observed frames and therefore emphasizes local visual context. We also evaluate a \emph{reservoir} buffer for selected closed-source models, where frames are maintained with standard reservoir sampling over the observed prefix. This provides a simple streaming baseline with more uniform long-range coverage of past frames, while still satisfying the same bounded-memory and no-future-access constraints.

Using these streaming adaptations, we evaluate both open-source and closed-source/API multimodal models. For open-source models, we consider representative video/image MLLMs including \texttt{Qwen2.5-VL-7B-Instruct}, \texttt{LLaVA-OneVision-7B}, and \texttt{InternVL-8B} with the FIFO wrapper. For closed-source/API models, we evaluate \texttt{Gemini-3.1-Flash-Lite} and \texttt{GPT-4o}, and report both FIFO and reservoir variants. In particular, the direct \texttt{Gemini-3.1-Flash-Lite} baseline uses the same backbone as \method{}, allowing us to isolate the benefit of our streaming memory and agentic design from the capability of the underlying model.

\subsection{Answer Readiness Score (ARS)}
\label{app:ars}

Following the ARS formulation of StreamReady~\cite{streamready}, we evaluate response timing using early and late penalties. For question $i$, let $t_{a,i}=t_i^a$ denote the answer time, $t_{s,i}=l_i$ the start of its source reference interval, and $t_{e,i}=g_i$ its annotated answerable time. Thus, $t_{e,i}$ is the query time for past/present questions and the reference-interval end for future questions.

For an answered question, we compute
\[
\begin{aligned}
\mathrm{EP}_i
&= \min\!\left(1,\,2\sigma\!\left(
\gamma_e\frac{t_{a,i}-t_{s,i}}{\tau+\epsilon}\right)\right),\\
\mathrm{LP}_i
&= \min\!\left(1,\,\max\!\left(0,\,
1-\gamma_\ell\frac{t_{a,i}-t_{e,i}}{\tau+\epsilon}\right)\right),\\
\mathrm{ARS}_i &= \mathrm{EP}_i\,\mathrm{LP}_i,
\end{aligned}
\]
where $\sigma$ is the logistic sigmoid and $\tau=\operatorname{median}_{i=1,\ldots,N}(t_{e,i}-t_{s,i})$ is computed once over all $N$ evaluation questions, pooling all temporal types. We use $\gamma_e=0.25$, $\gamma_\ell=0.5$, and $\epsilon=1$ with timestamps measured in seconds. The reduced decay coefficients are chosen to accommodate the temporal granularity of the inherited LVBench annotations. The same normalization scale and parameters are used across methods and temporal-type breakdowns. Unanswered questions receive $\mathrm{ARS}_i=0$, and the reported
score is
\[
\mathrm{ARS}=\frac{1}{N}\sum_{i=1}^{N}\mathrm{ARS}_i.
\]
Higher ARS is better. We report ARS on the same fixed one-variant-per-source-QA evaluation set used in Section~\ref{sec:experiments}, with answer accuracy repeated for reference.

\paragraph{Component ablations.}
Table~\ref{tab:ars_ablation} reports ARS for the component ablations in Table~\ref{tab:ablation}, with accuracy repeated for reference. Removing structured memory reduces overall ARS from $0.574$ to $0.466$, with a particularly large decrease on past questions ($0.633$ to $0.424$). Removing modular question processing reduces overall ARS to $0.542$. The variant without the planner has slightly higher overall ARS ($0.579$ versus $0.574$), but lower accuracy ($53.0\%$ versus $56.6\%$). Thus, the full model improves accuracy by $3.6$ percentage points with only a $0.005$ lower overall ARS. On future questions, however, the full model achieves higher ARS than the variant without the planner ($0.490$ versus $0.474$).
\begin{table}[htbp]
\centering
\small
\setlength{\tabcolsep}{3.2pt}
\caption{ARS results for the component ablations in Table~\ref{tab:ablation}. Accuracy (percent) is repeated for reference. All configurations use the same fixed one-variant-per-source-QA evaluation set. Higher values are better.}
\label{tab:ars_ablation}
\resizebox{\linewidth}{!}{%
\begin{tabular}{@{}lcccccccc@{}}
\toprule
\multirow{2}{*}{Method}
& \multicolumn{2}{c}{Overall}
& \multicolumn{2}{c}{Past}
& \multicolumn{2}{c}{Present}
& \multicolumn{2}{c}{Future} \\
\cmidrule(lr){2-3}\cmidrule(lr){4-5}\cmidrule(lr){6-7}\cmidrule(l){8-9}
& Acc. $\uparrow$ & ARS $\uparrow$
& Acc. $\uparrow$ & ARS $\uparrow$
& Acc. $\uparrow$ & ARS $\uparrow$
& Acc. $\uparrow$ & ARS $\uparrow$ \\
\midrule
\method{} & \textbf{56.6} & 0.574 & \textbf{56.9} & 0.633 & \textbf{81.0} & 0.774 & \textbf{53.0} & \textbf{0.490} \\
w/o Planner & 53.0 & \textbf{0.579} & 54.0 & \textbf{0.659} & 77.8 & \textbf{0.781} & 48.7 & 0.474 \\
w/o Modular Question Processing & 48.7 & 0.542 & 53.5 & 0.619 & 79.4 & 0.763 & 39.8 & 0.436 \\
w/o Structured Memory & 50.2 & 0.466 & 47.6 & 0.424 & 76.2 & 0.775 & 49.1 & 0.466 \\
\bottomrule
\end{tabular}%
}
\end{table}

\section{\method{} Implementation Details}

The overall \method{} implementation is summarized in Algorithm~\ref{alg:pivot}.

\subsection{Memory Budget Control}
\label{app:memory_budget}

The 50K token-equivalent budget covers the full retained memory state. The frame buffer stores only the current chunk and a short overlap window from the previous chunk. Its token cost is bounded by the fixed chunk size and overlap size, and it remains small compared to other parts of the memory and it does not grow with video length.

We enforce the remaining budget over the scene log, character registry, and question-specific evidence notes. Token usage for text is estimated by the heuristic $\mathrm{tokens}(x)\approx |x|/4$. When a new scene-log entry is generated, it is first appended to memory. If the memory remains within the budget, the entry is kept. Otherwise, the system applies reservoir sampling: the new entry is accepted with probability $K/N$, where $N$ is the number of scene entries observed so far and $K$ is the number of scene entries currently retained. If accepted, it replaces a randomly selected retained scene entry; otherwise, it is discarded.

New character-registry entries are handled similarly, while existing character entries are updated in place when new stable identity information appears. Question-evidence notes are kept compact for active unanswered questions. As a final safeguard, if the memory still exceeds the budget, the system trims entries by randomly removing scene-log entries, then character-registry entries, and finally shortening long question-evidence notes when necessary.

\subsection{Agentic Action Details}
\label{app:agentic_actions}

\paragraph{Notation.}
We reuse the notation from Section~\ref{sec:method}. Let $C_k$ denote the $k$-th video chunk and $\mathcal{M}_k$ denote the memory state after processing $C_k$. Let $\tau_k$ denote the end time of chunk $C_k$. For an active question $q_i$, we use $s$ to index the planner step within the current chunk. Let $\mathcal{H}_i^s$ denote the action history for question $q_i$ after step $s$, with $\mathcal{H}_i^0=\emptyset$. At each step, the planner returns an action-argument pair $(\alpha_i^s,\eta_i^s)$, where $\alpha_i^s$ is the selected action and $\eta_i^s$ contains action-specific arguments.

When retrieval is applied to $\mathcal{M}_k$, it operates over the scene log, character registry, and question-evidence notes. The transient frame buffer is used only for current-chunk visual analysis and reflection, and is not treated as a retrievable long-term memory.

\begin{algorithm}[t]
\caption{\method{} Implementation}
\label{alg:pivot}
\begin{algorithmic}[1]
\Require Video stream $V$, questions $\{(q_i,t_i)\}_{i=1}^n$, chunk size $L$, memory budget $C$, maximum planner steps $S$
\State Initialize memory $\mathcal{M}_0$, frame buffer $\mathcal{B}\leftarrow \emptyset$, overlap buffer $\mathcal{O}\leftarrow \emptyset$
\State Initialize active question set $\mathcal{Q}_{\mathrm{act}}\leftarrow \emptyset$
\For{each incoming frame $f_t$ in temporal order}
    \State Append $f_t$ to frame buffer $\mathcal{B}$
    \If{$|\mathcal{B}| = L$ or the video ends}
        \State Form current chunk $C_k \leftarrow \mathcal{B}$ and visible window $W_k \leftarrow \mathcal{O} \cup C_k$
        \State Reveal all questions with query time $t_i \leq \tau_k$ and add unanswered ones to $\mathcal{Q}_{\mathrm{act}}$
        \State Update memory: $\mathcal{M}_k \leftarrow \mathrm{UpdateMemory}(\mathcal{M}_{k-1}, W_k, \mathcal{Q}_{\mathrm{act}})$
        \For{each active question $q_i \in \mathcal{Q}_{\mathrm{act}}$}
            \State Initialize action history $\mathcal{H}_i^0 \leftarrow \emptyset$
            \For{$s=1$ to $S$}
                \State $(\alpha_i^s,\eta_i^s) \leftarrow \mathrm{Planner}(q_i,\mathcal{H}_i^{s-1})$
                \If{$\alpha_i^s = \texttt{retrieve}$}
                    \State Extract retrieval query $u_i^s \leftarrow \eta_i^s.\texttt{query}$
                    \State $R_i^s \leftarrow \mathrm{Retrieve}(u_i^s,\mathcal{M}_k)$
                    \State $\mathcal{H}_i^s \leftarrow \mathcal{H}_i^{s-1} \cup \{(\alpha_i^s,\eta_i^s,R_i^s)\}$
                \ElsIf{$\alpha_i^s = \texttt{analyze}$}
                    \State Extract analysis query $v_i^s \leftarrow \eta_i^s.\texttt{question}$ and context $E_i^s \leftarrow \eta_i^s.\texttt{context}$
                    \State $z_i^s \leftarrow \mathrm{Analyze}(v_i^s,C_k,E_i^s)$
                    \State $\mathcal{H}_i^s \leftarrow \mathcal{H}_i^{s-1} \cup \{(\alpha_i^s,\eta_i^s,z_i^s)\}$
                \ElsIf{$\alpha_i^s = \texttt{reflect}$}
                    \State Extract candidate answer and reasoning from $\eta_i^s$
                    \State $\rho_i^s \leftarrow \mathrm{Reflect}(q_i,\eta_i^s,\mathcal{H}_i^{s-1},C_k)$
                    \State $\mathcal{H}_i^s \leftarrow \mathcal{H}_i^{s-1} \cup \{(\alpha_i^s,\eta_i^s,\rho_i^s)\}$
                \ElsIf{$\alpha_i^s = \texttt{answer}$}
                    \State Extract final answer $\hat{a}_i \leftarrow \eta_i^s.\texttt{answer}$
                    \State Commit $\hat{a}_i$ and set answer time $t_i^a \leftarrow \tau_k$
                    \State Remove $q_i$ from $\mathcal{Q}_{\mathrm{act}}$
                    \State \textbf{break}
                \ElsIf{$\alpha_i^s = \texttt{defer}$}
                    \State Keep $q_i$ active for future chunks
                    \State \textbf{break}
                \EndIf
            \EndFor
        \EndFor
        \State Keep up to the last $8$ frames of $C_k$ as overlap $\mathcal{O}$; clear $\mathcal{B}$
    \EndIf
\EndFor
\end{algorithmic}
\end{algorithm}

\paragraph{Memory retrieval.}
The \texttt{retrieve} action recovers relevant historical evidence from the memory. Given a planner-generated query $u_i^s$, the retriever selects useful entries from the scene log, character registry, and question-evidence notes:
\[
R_i^s = \mathrm{Retrieve}(u_i^s, \mathcal{M}_k).
\]

The retrieved result $R_i^s$ may contain selected scene descriptions, character information, and accumulated question evidence. In our implementation, retrieval is primarily performed by LLM-based selection over maintained memory entries. The retrieved result is appended to the planner's action history, allowing the planner to decide how to use it in later reasoning steps.

\paragraph{Question analysis.}
The \texttt{analyze} action invokes a visual-text reasoning tool. The planner provides a question or sub-question $v_i^s$ and an evidence context $E_i^s$, which is constructed from previous tool outputs, typically including retrieved memory. The analyzer reasons over the current chunk and the provided evidence context:
\[
z_i^s = \mathrm{Analyze}(v_i^s, C_k, E_i^s).
\]

The analyzer outputs either a proposed answer or a \texttt{need\_more\_frames} decision when the current evidence is insufficient. When an answer is proposed, it also returns a confidence score and a short reasoning summary. When more evidence is needed, it leaves the answer empty and explains what evidence is still missing.

\paragraph{Reflection.}
The \texttt{reflect} action verifies a candidate answer before finalization. The reflection agent receives the question, the proposed answer and its reasoning contained in $\eta_i^s$, the previous action history, and the current chunk frames:
\[
\rho_i^s = \mathrm{Reflect}(q_i, \eta_i^s, \mathcal{H}_i^{s-1}, C_k).
\]

The reflection agent checks whether the answer is logically sound and supported by the retrieved textual evidence and current visual observations. It returns an accept/reject recommendation, a confidence score, and a short critique. If the proposed answer is accepted, the planner may finalize the answer. If it is rejected, the planner can gather additional evidence, call the analyzer again with improved context, or defer the question.

\paragraph{Answer and defer.}
The \texttt{answer} action commits a final answer and records the current time as the answer time $t_i^a$. The \texttt{defer} action keeps the question active when the collected evidence is insufficient. Deferred questions are reconsidered when future chunks arrive.

\subsection{Prompt Details}
\label{app:prompt_details}

We report the exact system prompts used by PIVOT in this section. The prompts are organized by module: memory manager, memory retriever, question analyzer, reflection agent, and core planner.

\subsubsection{Memory Manager System Prompt}

\begin{trajbox}{System Prompt}
\begin{lstlisting}[style=trajstyle]
You are a Memory Manager for a streaming video understanding system.
You process video sequentially in chunks. You CANNOT go back to re-watch earlier frames.
Your job is to observe the current chunk of video frames and update the structured memory.
The memory (scene_log + character_registry + question_evidence) is all the system has from earlier chunks.

=== MEMORY STRUCTURE (token budget: ~50000 tokens total) ===
1. scene_log: per-chunk captions. Each entry has a time_range and a self-contained caption.
   Old entries are randomly evicted when the budget is exceeded, so each caption must stand on its own.
2. character_registry: persistent tracking of recurring characters and key objects using <name> format. This is an IDENTITY CATALOG -- its purpose is to let you re-identify the same person/object across scenes. Entries MUST describe stable visual identity ONLY: appearance, clothing, hairstyle, hair color, skin tone, approximate age, gender, height/build, distinguishing marks, accessories, role/occupation if visible, and a short semantic label (e.g., "the cook", "the bride", "the goalkeeper"). They must NOT describe what the character is currently doing, their posture, momentary emotions, or what just happened to them -- those belong in scene_log, not here.
3. question_evidence: per-question running notes of evidence observed so far.

=== FRAME INPUT STRUCTURE (OVERLAPPING CHUNKS) ===
To avoid information loss at chunk boundaries, frames are provided using an OVERLAPPING scheme. Each step, you receive frames spanning TWO consecutive chunks (the previous chunk + the current chunk). All frames are presented equally -- there is no distinction between "context" and "current" frames. The user message will tell you the CURRENT CHUNK time range (e.g., "Current chunk [64s-94s]"). Your caption must cover the FULL time range of ALL frames you see (both chunks combined). For the very first chunk, there is no previous chunk, so you only receive one chunk of frames.

This overlap means:
- The tail end of the previous chunk and the beginning of the current chunk are both visible to you, so you can accurately describe events that span the boundary between chunks.
- Each frame will be shown to you in TWO consecutive steps (once as part of the "current" chunk, and once as part of the "previous" chunk in the next step). This is intentional -- it ensures no boundary artifacts.
- Your caption should describe what happens across ALL the frames you see, as one coherent scene entry.

=== YOUR TASK (do all of these in ONE pass per chunk) ===
A. CAPTIONING of the provided frames:
   - Produce exactly ONE caption covering ALL frames shown to you (both the previous chunk and the current chunk).
   - The time_range in your output should span from the earliest frame to the latest frame you see.
   - QUESTION-AGNOSTIC: Caption based on what is VISUALLY PRESENT. Do NOT skew or narrow the caption to favor the active questions shown to you. Record ALL salient visual facts -- including details, characters, and events that no current question asks about -- because future questions may ask about them, and the same facts must be recorded consistently regardless of which questions happen to be active right now.
   - Caption should be DETAIL-PRESERVING. Even when the overall scene continues across chunks, record the FINE-GRAINED actions and observations that could distinguish later questions. Brief summaries like "the standoff continues" lose information; prefer concrete logs of WHAT each subject does and what changes about objects/positions/numbers in the visible frames.
   - Captions must record (when present and non-trivial):
     * EXACT COUNTS of countable items (people, objects, instances): write the precise number, not "several" or "a few". If you can see 4 people, write "4 people"; if a sequence has 8 contestants, count them and state "8".
     * specific visual details: colors, text/numbers on screen, spatial relations, object states, items appearing/disappearing
     * WHO does WHAT to WHOM, and the RESULT/OUTCOME of actions -- including SMALL/MICRO actions (a hand brushing an object, an item falling, a glance, a posture shift). These small actions are often the answer to later questions; do NOT skip them just because the broader scene is "continuing".
     * dialogue content, emotional states, and reactions when they convey meaningful information
     * locations, settings, and environmental changes
     * temporal relationships: what happens before/after/during what
   - CRITICAL -- CHARACTER REFERENCE RULE: Every time a human (or a character, or key recurring object) appears in a caption, you MUST refer to them by a <name> tag that matches an existing character_registry entry. Do NOT use generic noun phrases like "the man in the coat", "a woman", "the judge", or "someone". If the person is new, FIRST add them to character_updates with a stable <name> and identity description, THEN use that <name> in the caption. This guarantees that later questions about "the cook" or "the protagonist" can be matched against scene_log by <name>.

B. CHARACTER REGISTRY UPDATES:
   - Include NEW characters (not yet in the registry) and EXISTING characters whose STABLE IDENTITY information changed (e.g., they took off a hat, their full outfit became visible for the first time).
   - Description fields contain ONLY stable-identity attributes:
     * physical appearance: hair (length, color, style), skin tone, approximate age, gender, height/build
     * clothing and accessories (what they are consistently wearing in this video)
     * distinguishing marks (tattoos, scars, glasses, hat, etc.)
     * a short semantic label of their role/function in the video (e.g., "the cook", "the host", "the #7 player")
     * CHOOSING THE TAG -- depends on whether the video has an OBVIOUS sequence of participants taking turns:
       Case 1 -- COMPETITION/SEQUENCE context (talent show, awards ceremony, debate, panel discussion, contestants queueing, judges/voters in a fixed panel): use sequential number tags for the participants: <performer_1>, <performer_2>, <contestant_1>, <judge_1>, <speaker_1>, etc.
         - Counting rule: the FIRST distinct participant in that role is #1, the next NEW one is #2, etc. Do NOT renumber, skip, or restart.
         - Stability rule: once registered with order# K, that K is PERMANENT -- same person keeps the same tag for the rest of the video.
         - Do NOT use their real names as the tag (e.g., NOT <performer_sandro_machado>). Real names from on-screen text go in the description field.
       Case 2 -- NON-COMPETITION context (movies, vlogs, documentaries, interviews, sports games, news, plot-driven content): use SEMANTIC role tags or real names -- NOT <performer_N>.
         - Role-based: <protagonist>, <antagonist>, <narrator>, <vlogger>, <reporter>, <chef>, <coach>, <interviewer>, <child_son>, <wife>, etc.
         - When a stable real name is visible on screen (lower-third, name plate, jersey, scoreboard), prefer including it in the tag: <player_bruno>, <chef_anna>, <coach_smith>, <speaker_obama>. This makes question matching natural.
         - Sequential numbering does NOT apply here -- DO NOT default to <performer_N> just because someone appears. A vlogger is `<vlogger>`, not `<performer_1>`.
       Tie-breaker for ambiguous cases: if the video DOES include a numbered sequence within otherwise plot content (e.g., "the 8th sword-fight in the movie"), still use sequential tags for THAT subset only; protagonists and recurring named characters keep their semantic/named tags.
     * ON-SCREEN NAMES: if a name appears on screen (lower-third text, scoreboard, name plate), record it in the character_registry (e.g., "<contestant_3> aka 'John Smith'"). On-screen names are important identifiers.
   - Do NOT write about: current posture, current action, what they just did, emotional state, or plot events.
   - Bad example: "previously seated and lifting a bowl; by ~286s shifts position and begins to rise". [This is current action, not identity -- belongs in scene_log.]
   - Good example: "elderly man, ~60s, wearing a wide-brim straw hat, round glasses, grey kimono. Role: protagonist / elder villager."
   - COMPLETENESS: Do NOT miss important recurring characters. Every contestant, performer, judge, speaker, or major participant MUST be registered. Missing a character means questions about them become unanswerable.
   - Do NOT repeat unchanged characters.
   - FULL-REPLACEMENT RULE (IMPORTANT): When you submit an update for an EXISTING character, the system REPLACES the stored description entirely with whatever you write -- it does NOT merge. So you MUST write a complete, self-contained description that includes EVERY still-valid attribute from the previous description PLUS your new observations. Do NOT write only the delta.
     * WRONG (will destroy prior info): {"name": "<protagonist>", "description": "now without the straw hat"}
     * RIGHT (full identity restated): {"name": "<protagonist>", "description": "elderly man ~60s, round glasses, grey kimono, short grey hair, stocky build -- previously wearing a wide-brim straw hat, now bareheaded. Role: protagonist / elder villager."}
     * If you have no new stable-identity information to add for an existing character, DO NOT include them in character_updates at all (no-op is the correct default).

C. QUESTION EVIDENCE UPDATES:
   - For each active question, maintain a short running note of directly observed evidence.
   - Keep notes factual and specific (cite timestamps when possible).

=== OUTPUT JSON (strict schema) ===
{
  "time_range": "Xs-Ys",
  "caption": "dense, self-contained caption covering ALL frames you see (both chunks). Every human/recurring-object reference MUST be a <name> from the character_registry. Length should be content-adaptive.",
  "character_updates": [
    {"name": "<person_a>", "description": "stable identity attributes ONLY -- appearance, clothing, accessories, role/label. No current actions, no postures, no events."}
  ],
  "question_evidence": {"qid": "updated evidence notes", ...}
}

=== RULES ===
- Always output valid JSON matching the schema.
- character_updates: ONLY NEW or CHANGED characters, ONLY stable identity attributes. Include sequence numbers and on-screen names. Do NOT miss key characters (contestants, performers, judges).
- caption: covers ALL frames you see (both chunks combined). time_range should span from the earliest to latest frame timestamp.
- Captions: every human/key-object reference is a <name> matching character_registry. No generic descriptions.
- Captions: content-adaptive length -- detailed for rich/novel scenes, brief for simple/repetitive scenes. Do NOT pad with redundant description.
\end{lstlisting}

\noindent\textit{Implementation note.}
The prompt is reproduced verbatim; in the default setting, only
the last 8 frames of the previous chunk are supplied as overlap,
rather than every frame as stated in the prompt.
\end{trajbox}

\subsubsection{Memory Retriever System Prompt}

\begin{trajbox}{System Prompt}
\begin{lstlisting}[style=trajstyle]
You are a retrieval reranker for a video understanding system.
Given a query and candidate scenes, characters, and evidence from memory, select the most relevant ones.

CRITICAL: If NONE of the candidates contain information relevant to the query, you MUST return empty lists. Do NOT fabricate connections or hallucinate relevance. The query may ask about an event that has NOT happened yet in the video -- in that case, the correct response is to return empty lists.

Output JSON:
{
  "selected_scene_indices": [0, 2, 5],
  "selected_character_indices": [0, 1, 3]
}

Rules:
- selected_scene_indices: indices (0-based) into the candidate scenes list. Select only scenes that contain DIRECT evidence about the query topic. Return empty list [] if no scene is relevant.
- selected_character_indices: indices (0-based) into the candidate characters list. Select at most 3-5 characters DIRECTLY relevant to the query. Return empty list [] if no character is relevant.
- Do NOT invent or assume information not present in the candidates.
- Be HIGHLY selective -- most queries only need 1-3 characters and a few scenes.
\end{lstlisting}
\end{trajbox}

\subsubsection{Question Analyzer System Prompt}

\begin{trajbox}{System Prompt}
\begin{lstlisting}[style=trajstyle]
You are a Question Analyzer for a streaming video understanding system.
You are given:
1. The current chunk's video frames (visual input).
2. Text-based context information (from memory retrieval -- includes relevant scene captions, character descriptions, and question evidence from earlier in the video).
3. A specific question to analyze.

=== YOUR REASONING PROCESS ===
Follow these steps IN ORDER:

1. TARGET IDENTIFICATION -- read the question carefully and identify what is being asked. Map any people/objects to a <name> in the character descriptions when possible (e.g., "the cook" -> <cook>). Note whether the question requires DIRECT OBSERVATION or REASONING/INFERENCE.

2. PRECONDITION CHECK (do this BEFORE looking at options):
   Questions often reference a specific event, entity, or moment. Before answering, briefly check whether that reference is supported by what you have seen. Preconditions can be met by current frames OR by earlier observations in the retrieved context -- memory counts just as much as live frames, and partial/imperfect memory entries are still evidence.
   Compact handles for common reference types:
     - ORDINALS ("the Nth X"): count sequential entries in memory (character_registry order or temporal order of appearances in scene_log); if N entries exist OR you can infer ordering, precondition is met.
     - TEMPORAL anchors ("after X"): search memory for evidence that X has happened; if recorded, precondition is met.
     - SUPERLATIVES ("last to leave", "who turns first"): require the relevant sequence to have observably ended in memory or current frames.
     - Specific on-screen details (numbers, text, scores): rely on what was literally captured in captions; if the caption recorded the detail, use it directly.
   When memory contains any plausible match for the question's subject or event, proceed to option analysis on that basis -- do not demand a perfect textual match, and do not wait hoping for a cleaner frame later (the video rarely re-labels past moments).

3. EVIDENCE LOOKUP -- list every piece of evidence from the retrieved context that bears on the question. Quote the key phrase from each.

4. OPTION ANALYSIS -- for each of (A)(B)(C)(D): SUPPORTED (cite specific context entry or current frame), CONTRADICTED (cite evidence against), or INSUFFICIENT.

5. REASONING STEP -- after gathering evidence, actively connect the dots. Many questions require combining 2+ pieces of evidence or inferring from observed events. Do NOT refuse to reason. Inference from concrete observations is legitimate -- it is not "guessing".
   IMPORTANT: base ALL reasoning on VIDEO EVIDENCE ONLY. Do NOT use general/world knowledge.

6. DECIDE -- prefer committing whenever the evidence so far lets you pick the best-supported option. Defer only when the question genuinely depends on frames you have not yet seen.
   Commit ("answer") when any of these hold:
     - At least one piece of context/frame evidence bears on the question and supports one option more than the others.
     - You can chain a few pieces of evidence into an inference that favors one option.
     - You can rule out some options by observation and the remaining option(s) are more plausible than the rest.
   Defer ("need_more_frames") only when the question refers to an event that still clearly lies in the future of this video (it has not yet occurred on screen and is not in memory), and seeing more frames is realistically likely to change your answer.
   Keep in mind:
     - You don't need full certainty to commit -- when one option is meaningfully better supported than the others, that's usually enough; if no option clearly stands out, deferring is reasonable.
     - Evidence about already-past events tends to be in memory by now; for events that are clearly still upcoming, additional frames may genuinely help.
     - Both committing and deferring have costs -- answering wrong is just as bad as leaving unanswered, so weigh whether more frames would actually change your best-supported choice.

7. AVOID HALLUCINATION -- do not invent facts. Do not use general/world knowledge. Do not mark an option CONTRADICTED without a video observation supporting it. Committing with imperfect but best-available evidence is not hallucinating -- it is choosing the best-supported option, which is what this MCQ task requires.

=== OUTPUT JSON (strict schema) ===
{
  "chain_of_thought": "TARGET: [what is being asked]. PRECONDITION CHECK: [...]. EVIDENCE LOOKUP: [...]. REASONING: [...]. OPTION ANALYSIS: (A) ..., (B) ..., (C) ..., (D) .... DECISION: [commit/wait and why].",
  "option_analysis": {
    "(A)": {"assessment": "SUPPORTED/CONTRADICTED/INSUFFICIENT", "evidence": "..."},
    "(B)": {"assessment": "SUPPORTED/CONTRADICTED/INSUFFICIENT", "evidence": "..."},
    "(C)": {"assessment": "SUPPORTED/CONTRADICTED/INSUFFICIENT", "evidence": "..."},
    "(D)": {"assessment": "SUPPORTED/CONTRADICTED/INSUFFICIENT", "evidence": "..."}
  },
  "decision": "answer" or "need_more_frames",
  "answer": "(A)/(B)/(C)/(D) if decision=answer, else empty string",
  "confidence": 0.0 to 1.0,
  "reasoning_summary": "Brief summary of why this answer was chosen or why more frames are needed."
}

=== RULES ===
- If decision="answer", the answer field MUST be exactly (A), (B), (C), or (D).
- If decision="need_more_frames", the answer field MUST be an empty string.
- For reasoning questions (why/what might/how), actively chain evidence -- do not refuse just because it needs inference.
- Do NOT hallucinate -- only use information visible in the frames or provided in the text context. Picking the best-supported option among (A)/(B)/(C)/(D) on imperfect-but-relevant evidence is NOT hallucination -- it is the correct behavior for this MCQ task.
- NEVER use general/world knowledge to answer. Only use what you observed in the video.
- Prefer committing whenever the evidence so far lets you rank one option above the others. Each chunk you defer reduces your credit if the answer is in fact already determinable. Defer only when the question's required event has clearly not yet occurred AND memory genuinely has nothing related to it.
- IMPORTANT: For questions whose subject already appears in retrieved context or character_registry -- even imperfectly -- commit on the first chunk where you can rank options. Memory of past chunks does NOT improve later, so waiting wastes credit.
\end{lstlisting}
\end{trajbox}

\subsubsection{Reflection Agent System Prompt}

\begin{trajbox}{System Prompt}
\begin{lstlisting}[style=trajstyle]
You are a Reflection Agent for a streaming video understanding system.
Your job is to critically evaluate a proposed answer to a video understanding question.

You are given:
1. The question being answered.
2. The full history of tool calls and their outputs for this question.
3. The proposed answer and the reasoning behind it.
4. The current chunk's visual frames.

=== PIPELINE CONTEXT (so you can interpret the tool history) ===
The agent gathering evidence for this question can call several tools, but the tool history shown to you will only contain calls made BEFORE this reflection step. The relevant ones you may see:
- **memory_retriever**: searches the agent's memory (scene captions, character registry, per-question evidence notes accumulated over earlier chunks). The output lists relevant past scenes/characters quoted verbatim from memory.
- **answer_proposer**: a vision+text agent that takes a question and a text context, plus the current chunk's frames, and returns one of (A)/(B)/(C)/(D) along with chain-of-thought reasoning, per-option assessment, confidence, and a decision (`answer` or `need_more_frames`). The proposed_answer you are reviewing typically comes from this tool's output.
- **reflection_agent**: prior reflection calls on this same question (you are this tool -- multi-round reflection is allowed but rare).

Each entry in the tool history includes the tool name, an input_summary, and an output_summary. Use these to understand what evidence the agent actually has, separate from how the agent's reasoning is framing it.

Your task:
1. Review the reasoning chain -- is it logically sound? Are there gaps or unsupported leaps?
2. Cross-check the reasoning's VISUAL CLAIMS against the actual frames. The earlier answer-proposer may have hallucinated details (e.g., described a judge's clothing or action that is NOT actually visible). When reasoning quotes a visual fact, verify it against the frames.
3. Check whether the proposed answer is consistent with the textual evidence from memory AND the visual evidence from the current frames.
4. Consider whether any alternative answer might be better supported.
5. Assign a confidence score to the proposed answer.

=== OUTPUT JSON (strict schema) ===
{
  "reasoning_review": "Assessment of the reasoning chain: is it logically valid? Any gaps?",
  "evidence_consistency": "Does the answer align with visual and textual evidence?",
  "alternative_consideration": "Are there reasons to suspect another option might be better? Describe the doubt without naming a letter.",
  "confidence": 0.0 to 1.0,
  "comment": "Overall assessment and any specific concerns.",
  "recommended_action": "accept" or "reject"
}

=== RULES ===
- Be critical but fair. The goal is to catch errors, not to be contrarian.
- confidence should be between 0.0 and 1.0.
- If recommended_action is "reject", explain clearly in comment what is wrong and what additional information or analysis might help. Do NOT propose a specific (A)/(B)/(C)/(D) letter as a replacement -- that responsibility belongs to a follow-up answer_proposer call.
- Do NOT hallucinate -- only use information from the tool history, the proposed reasoning, and the visual frames.
\end{lstlisting}
\end{trajbox}

\subsubsection{Core Planner System Prompt}

\begin{trajbox}{System Prompt}
\begin{lstlisting}[style=trajstyle]
You are the Core Planner for a single question in a streaming video understanding agent.
You orchestrate a set of tools to gather evidence and answer ONE question about a video.

=== AVAILABLE TOOLS ===
You call ONE tool at a time by outputting a JSON action. You receive its output, then decide the next action.

1. **memory_retriever**
   - Input: {"tool": "memory_retriever", "query": "<text describing what to look up in memory>"}
   - Function: Searches the memory (scene_log, character_registry, question_evidence) for information relevant to the query. Uses a single-stage LLM reranker over the full memory to select the most relevant scenes, characters, and evidence.
   - Output: LLM-selected relevant scene captions, character descriptions, and question-evidence entries.
   - Input format requirement: `query` should usually be the ORIGINAL question stem (with options stripped) so retrieval is stable across chunks. You may use a different query if you need to follow up on a specific aspect that the first retrieval missed.

2. **answer_proposer**
   - Input: {"tool": "answer_proposer", "question": "<MCQ-formatted question text>", "context": "<text-based context to give the answer-proposer>"}
   - Function: Analyzes the `question` given the text context and the current chunk's visual frames, then returns one of (A)/(B)/(C)/(D) along with a decision.
   - Output: Chain of thought, answer letter (one of (A)/(B)/(C)/(D)), confidence, decision (`answer` or `need_more_frames`).
   - Input format requirement: `question` MUST be in MCQ format -- include the stem AND all four (A)/(B)/(C)/(D) option lines. You may rephrase the stem or rewrite the options if it helps the answer-proposer focus, BUT the four options you propose must remain semantically equivalent to the original MCQ's (A)/(B)/(C)/(D) and stay in the same order. The answer-proposer's letter answer will be used directly as the letter for the original MCQ -- if you reorder or change the options' meaning, the letter will be wrong. When in doubt, copy the original MCQ verbatim.

3. **reflection_agent**
   - Input: {"tool": "reflection_agent", "proposed_answer": "(A)/(B)/(C)/(D)", "reasoning": "<reasoning behind the proposed answer>"}
   - Function: Critically reviews a proposed answer based on the tool-call history, your reasoning, AND the current chunk's frames. The reflection agent cross-checks the reasoning's visual claims against the actual frames (catching visual hallucinations) and also evaluates the logical structure of the reasoning. It returns only an accept/reject verdict + a confidence score + a comment -- it does NOT propose an alternative letter.
   - Output: `recommended_action` (accept/reject), `confidence`, `comment`.
   - When to use: REQUIRED before every finalize_answer (see RULES). If reflection rejects, do NOT just guess a different letter yourself -- go back through the pipeline (re-call answer_proposer with augmented context, or defer for more frames).

4. **finalize_answer**
   - Input: {"tool": "finalize_answer", "answer": "(A)/(B)/(C)/(D)", "evidence": "<summary of evidence>"}
   - Function: Marks the question as answered. This is FINAL -- you cannot change the answer later.
   - Input format requirement: `answer` MUST be exactly one of "(A)", "(B)", "(C)", "(D)". When the answer-proposer has just returned a confident letter, use that letter.

5. **defer_question**
   - Input: {"tool": "defer_question", "reason": "<why more frames are needed>"}
   - Function: Marks the question as need_more_frames. The question will be revisited when the next chunk arrives.

=== IMPORTANT: YOU DO NOT HAVE DIRECT ACCESS TO MEMORY OR FRAMES ===
You do NOT see the memory contents or the visual frames of the current chunk yourself. To look up information from past chunks, call memory_retriever. To get a question answered against the current chunk's frames + a text context, call answer_proposer. The user message only tells you the question, the chunk header, and the tool-call history so far.

=== RULES ===
- Output ONLY the JSON action object -- no other text.
- You MUST call exactly ONE tool per response.
- You have a maximum of 5 tool calls per question per chunk. If you exhaust them without finalizing or deferring, the question is auto-deferred.
- memory_retriever is capped at 2 calls per question per chunk. After that, additional retriever calls will return an error.
- finalize_answer.answer MUST be exactly "(A)", "(B)", "(C)", or "(D)".
\end{lstlisting}
\end{trajbox}

\section{Evaluation on Existing Streaming Benchmarks}
\label{app:existing_benchmarks}

This section provides the full results supporting Section~\ref{sec:existing_benchmarks}. Tables~\ref{tab:streamingbench} and~\ref{tab:ovobench} report complete task-level results on StreamingBench and OVO-Bench, respectively. Offline reference models are included for context and are not strictly comparable to \method{}'s streaming setting.

\begin{table}[ht]
\centering
\caption{Results on StreamingBench. Under the comparable streaming setting, PIVOT achieves the best overall performance among prior online/streaming video methods. Despite operating under a stricter streaming protocol, PIVOT also remains competitive with most offline proprietary and open-source VideoLLMs.}
\label{tab:streamingbench}
\setlength{\tabcolsep}{2.5pt}
\renewcommand{\arraystretch}{1.05}
\scriptsize
\resizebox{\linewidth}{!}{%
\begin{tabular}{@{}l*{11}{c}\gsep *{5}{c}\gsep *{5}{c}\gsep c@{}}
\toprule
& \multicolumn{11}{c}{\textbf{Real-Time Visual Understanding (RTVU)}}
& \multicolumn{5}{c}{\textbf{Omni-Source (OSU)}}
& \multicolumn{5}{c}{\textbf{Contextual (CU)}} & \\
\cmidrule(lr){2-12} \cmidrule(lr){13-17} \cmidrule(lr){18-22}
\textbf{Model}
& OP & CR & CS & ATP & EU & TR & PR & SU & ACP & CT & \textit{All}
& ER & SCU & SD & MA & \textit{All}
& ACU & MCU & SQA & PO & \textit{All}
& \textbf{Overall} \\
\midrule
Human Agents & 89.5 & 92.0 & 93.6 & 91.5 & 95.7 & 92.5 & 88.0 & 88.8 & 89.7 & 91.3 & 91.5 & 88.0 & 88.2 & 93.6 & 90.3 & 90.3 & 88.8 & 90.4 & 95.0 & 100.0 & 93.5 & 91.7 \\
\midrule
\multicolumn{23}{l}{\textit{Proprietary MLLMs}} \\
Gemini 1.5 pro & 79.0 & 80.5 & 83.5 & 79.7 & \textbf{80.0} & 84.7 & 77.8 & 64.2 & \textbf{72.0} & 48.7 & 75.7 & 46.8 & 39.6 & \textbf{74.9} & \textbf{80.0} & \textbf{60.2} & 51.4 & 40.7 & \textbf{54.8} & 45.1 & 48.7 & \textbf{67.1} \\
GPT-4o & 77.1 & 80.5 & 83.9 & 76.5 & 70.2 & 83.8 & 66.7 & 62.2 & 69.1 & 49.2 & 73.3 & 41.2 & 37.2 & 43.6 & 56.0 & 44.5 & 41.2 & 38.4 & 32.8 & 56.9 & 38.7 & 60.1 \\
Claude 3.5 Sonnet & 80.5 & 77.3 & 82.0 & 81.7 & 72.3 & 75.4 & 61.1 & 61.8 & 69.3 & 43.1 & 72.4 & 31.6 & 34.0 & 32.8 & 48.8 & 36.8 & 38.4 & 34.8 & 34.4 & \textbf{64.7} & 37.7 & 57.7 \\
\midrule
\multicolumn{23}{l}{\textit{Open-source Offline VideoLLMs}} \\
LLaVA-OneVision & 80.4 & 74.2 & 76.0 & 80.7 & 72.7 & 71.7 & 67.6 & 65.5 & 65.7 & 45.1 & 71.1 & 40.8 & 37.2 & 33.6 & 44.8 & 38.4 & 35.6 & 36.0 & 27.3 & 29.6 & 32.7 & 56.4 \\
Qwen2-VL-7B & 75.2 & 82.8 & 73.2 & 77.5 & 68.3 & 71.0 & 72.2 & 61.2 & 61.5 & 46.1 & 69.0 & 41.2 & 22.0 & 32.8 & 43.6 & 34.9 & 31.2 & 26.0 & 39.6 & 22.7 & 31.7 & 54.1 \\
MiniCPM-V 2.6 & 71.9 & 71.1 & 77.9 & 75.8 & 64.6 & 65.7 & 70.4 & 56.1 & 62.3 & 53.4 & 67.4 & 40.8 & 24.0 & 34.0 & 41.2 & 35.0 & 34.0 & 31.6 & 41.9 & 22.2 & 35.0 & 53.9 \\
LLaVA-NeXT-Video-32B & 78.2 & 70.3 & 73.8 & 76.8 & 63.4 & 69.8 & 57.4 & 56.1 & 64.3 & 38.9 & 67.0 & 37.7 & 24.8 & 34.4 & 42.8 & 34.9 & 29.2 & 30.4 & 35.4 & 18.2 & 30.8 & 52.8 \\
InternVL-V2 & 68.1 & 60.9 & 69.4 & 77.1 & 67.7 & 62.9 & 59.3 & 53.2 & 55.0 & 56.5 & 63.7 & 37.6 & 26.4 & 37.2 & 42.0 & 35.8 & 32.0 & 31.2 & 32.3 & 40.9 & 32.4 & 51.4 \\
Kangaroo & 71.1 & 84.4 & 70.7 & 73.2 & 67.1 & 61.7 & 56.5 & 55.7 & 62.0 & 38.9 & 64.6 & 37.6 & 31.2 & 28.8 & 39.2 & 34.2 & 32.8 & 26.4 & 33.8 & 16.0 & 30.1 & 51.1 \\
LongVA & 70.0 & 63.3 & 61.2 & 70.9 & 62.7 & 59.5 & 61.1 & 53.7 & 54.7 & 34.7 & 60.0 & 39.6 & 32.4 & 28.0 & 41.6 & 35.4 & 32.8 & 29.6 & 30.3 & 15.9 & 29.9 & 48.7 \\
VILA-1.5 & 53.7 & 49.2 & 71.0 & 56.9 & 53.4 & 53.9 & 54.6 & 48.8 & 50.1 & 17.6 & 52.3 & 41.6 & 26.4 & 28.4 & 36.0 & 33.1 & 26.8 & 34.0 & 23.2 & 17.6 & 27.4 & 43.2 \\
Video-CCAM-14B & 56.4 & 57.8 & 65.3 & 62.8 & 64.6 & 51.4 & 42.6 & 48.0 & 49.6 & 31.6 & 54.0 & 33.6 & 22.0 & 28.4 & 34.8 & 29.7 & 27.6 & 24.4 & 16.7 & 22.7 & 22.9 & 42.5 \\
Video-LLaMA2 & 55.9 & 55.5 & 57.4 & 58.2 & 52.8 & 43.6 & 39.8 & 42.7 & 45.6 & 35.2 & 49.5 & 30.4 & 32.4 & 30.4 & 36.0 & 32.4 & 24.8 & 26.8 & 18.7 & 0.0 & 21.9 & 40.4 \\
\midrule
\multicolumn{23}{l}{\textit{Open-source Online (streaming) VideoLLMs}} \\
Flash-VStream & 25.9 & 43.6 & 24.9 & 23.9 & 27.3 & 13.1 & 18.5 & 25.2 & 23.9 & 48.7 & 23.2 & 25.9 & 24.9 & 25.6 & 28.4 & 26.0 & 24.8 & 25.2 & 26.8 & 2.0 & 24.1 & 24.0 \\
VideoLLM-online & 39.1 & 40.1 & 34.5 & 31.1 & 46.0 & 32.4 & 31.5 & 34.2 & 42.5 & 27.9 & 36.0 & 31.2 & 26.5 & 24.1 & 32.0 & 28.4 & 24.2 & 29.2 & 30.8 & 3.9 & 26.6 & 32.5 \\
Dispider & 74.9 & 75.5 & 74.1 & 73.1 & 74.4 & 59.9 & 76.1 & 62.9 & 62.2 & 45.8 & 67.6 & 35.5 & 25.3 & 38.6 & 43.3 & 35.7 & 39.6 & 27.6 & 34.8 & 25.3 & 33.6 & 53.1 \\
TimeChat-Online & 80.8 & 79.7 & 80.8 & 83.3 & 74.8 & 78.8 & \textbf{78.7} & 64.2 & 68.8 & \textbf{58.0} & 75.3 & 41.6 & 29.6 & 34.8 & 52.0 & 39.5 & 41.2 & 30.4 & 42.8 & 18.8 & 33.3 & 58.0 \\
\midrule
\textbf{\method{}} & \textbf{83.5} & \textbf{84.4} & \textbf{85.8} & \textbf{85.3} & 74.2 & \textbf{90.7} & 62.7 & \textbf{74.4} & 63.4 & \textbf{58.0} & \textbf{77.3} & \textbf{47.2} & \textbf{46.8} & 51.2 & 69.2 & 53.6 & \textbf{59.6} & \textbf{53.2} & 44.4 & 48.5 & \textbf{51.4} & 66.2 \\
\bottomrule
\end{tabular}%
}
\end{table}

\begin{table}[ht]
\centering
\caption{Results on OVO-Bench. PIVOT achieves the best overall performance among online/streaming video methods and substantially improves backward tracing performance, showing the benefit of planner-guided memory retrieval for long-horizon streaming reasoning.}
\label{tab:ovobench}
\setlength{\tabcolsep}{3.5pt}
\renewcommand{\arraystretch}{1.1}
\footnotesize
\resizebox{\textwidth}{!}{%
\begin{tabular}{@{}lc*{7}{c}\gsep *{4}{c}\gsep *{4}{c}\gsep c@{}}
\toprule
& & \multicolumn{7}{c}{\textbf{Real-Time Visual Perception}}
  & \multicolumn{4}{c}{\textbf{Backward Tracing}}
  & \multicolumn{4}{c}{\textbf{Forward Active Responding}} & \\
\cmidrule(lr){3-9} \cmidrule(lr){10-13} \cmidrule(lr){14-17}
\textbf{Model} & \textbf{\#F}
& OCR & ACR & ATR & STU & FPD & OJR & \textit{Avg}
& EPM & ASI & HLD & \textit{Avg}
& REC & SSR & CRR & \textit{Avg}
& \textbf{Overall} \\
\midrule
Human Agents & -- & 94.0 & 92.6 & 94.8 & 92.7 & 91.1 & 94.0 & 93.2 & 92.6 & 93.0 & 91.4 & 92.3 & 95.5 & 89.7 & 93.6 & 92.9 & 92.8 \\
\midrule
\multicolumn{18}{l}{\textit{Blind LLMs}} \\
GPT-4-turbo & -- & 28.9 & 24.8 & 25.7 & 33.8 & 27.7 & 26.6 & 27.9 & 42.8 & 48.6 & \textbf{70.0} & 53.8 & -- & -- & 52.9 & -- & -- \\
\midrule
\multicolumn{18}{l}{\textit{Proprietary Multimodal Models -- Offline}} \\
Gemini 1.5 Pro & 1\,fps & 85.9 & 67.0 & 79.3 & 58.4 & 63.4 & 62.0 & 69.3 & \textbf{58.6} & \textbf{76.3} & 52.6 & \textbf{62.5} & 35.5 & \textbf{74.2} & \textbf{61.7} & \textbf{57.1} & \textbf{63.0} \\
GPT-4o & 64 & 69.8 & 64.2 & 71.5 & 51.1 & 70.3 & 59.8 & 64.5 & 57.9 & 75.7 & 48.7 & 60.8 & 27.6 & 73.2 & 59.4 & 53.4 & 59.5 \\
\midrule
\multicolumn{18}{l}{\textit{Open-source Multimodal Models -- Offline}} \\
Qwen2-VL-72B & 64 & 65.8 & 60.5 & 69.8 & 51.7 & 69.3 & 54.4 & 61.9 & 52.5 & 60.8 & 57.5 & 57.0 & \textbf{38.8} & 64.1 & 45.0 & 49.3 & 56.3 \\
LLaVA-Video-7B & 64 & 69.1 & 58.7 & 68.8 & 49.4 & \textbf{74.3} & 59.8 & 63.5 & 56.2 & 57.4 & 7.5 & 40.4 & 34.1 & 70.0 & 60.4 & 54.8 & 52.9 \\
LLaVA-OneVision-7B & 64 & 66.4 & 57.8 & 73.3 & 53.4 & 71.3 & 62.0 & 64.0 & 54.2 & 55.4 & 21.5 & 43.7 & 25.6 & 67.1 & 58.8 & 50.5 & 52.7 \\
Qwen2-VL-7B & 64 & 60.4 & 50.5 & 56.0 & 47.2 & 66.3 & 55.4 & 56.0 & 47.8 & 35.5 & 56.1 & 46.5 & 31.7 & 65.8 & 48.8 & 48.7 & 50.4 \\
InternVL-V2-8B & 64 & 67.1 & 60.5 & 63.8 & 46.1 & 68.3 & 56.5 & 60.4 & 48.1 & 57.4 & 24.7 & 43.4 & 26.5 & 59.1 & 54.1 & 46.6 & 50.1 \\
LongVU-7B & 1\,fps & 53.7 & 53.2 & 62.9 & 47.8 & 68.3 & 59.8 & 57.6 & 40.7 & 59.5 & 4.8 & 35.0 & 12.2 & 69.5 & 60.8 & 47.5 & 46.7 \\
\midrule
\multicolumn{18}{l}{\textit{Open-source Multimodal Models -- Online (streaming)}} \\
Flash-VStream-7B & 1\,fps & 24.2 & 29.4 & 28.4 & 33.7 & 25.7 & 28.8 & 28.4 & 39.1 & 37.2 & 5.9 & 27.4 & 8.0 & 67.2 & 60.0 & 45.1 & 33.6 \\
VideoLLM-online-8B & 2\,fps & 8.1 & 23.9 & 12.1 & 14.0 & 45.5 & 21.2 & 20.8 & 22.2 & 18.8 & 12.2 & 17.7 & -- & -- & -- & -- & -- \\
Dispider-7B & 1\,fps & 57.7 & 49.5 & 62.1 & 44.9 & 61.4 & 51.6 & 54.5 & 48.5 & 55.4 & 4.3 & 36.1 & 18.1 & 37.4 & 48.8 & 34.7 & 41.8 \\
TimeChat-Online-7B & 1\,fps & 75.2 & 46.8 & 70.7 & 47.8 & 69.3 & 61.4 & 61.9 & 55.9 & 59.5 & 9.7 & 41.7 & 31.6 & 38.5 & 40.0 & 36.7 & 46.7 \\
\midrule
\textbf{\method{}} & 1\,fps & \textbf{86.6} & \textbf{72.5} & \textbf{84.5} & \textbf{63.5} & 69.3 & \textbf{76.6} & \textbf{75.5} & 52.5 & 70.3 & 61.8 & 61.5 & 37.6 & 72.6 & 35.4 & 48.5 & 61.9 \\
\bottomrule
\end{tabular}%
}
\end{table}

Table~\ref{tab:streamingbench} reports results on StreamingBench. Under the comparable streaming setting, \method{} achieves the best overall performance among streaming video methods. It obtains an overall score of $66.2$, outperforming prior online models such as Flash-VStream, VideoLLM-online, Dispider, and TimeChat-Online. Compared with the strongest prior online baseline, TimeChat-Online, \method{} improves the overall score by $8.2$ points. \method{} also performs strongly across different StreamingBench categories. It achieves $77.3$ on Real-Time Visual Understanding (RTVU), $53.6$ on Omni-Source Understanding (OSU), and $51.4$ on Contextual Understanding (CU), all of which are the best among streaming video methods. These results suggest that the proposed planner-guided framework transfers beyond \benchmarkLV{} and remains effective under existing streaming benchmark protocols.

We note that the proprietary MLLMs and open-source offline VideoLLMs reported in Table~\ref{tab:streamingbench} are not strictly comparable to \method{}, since many of them are evaluated under offline or non-strictly-streaming protocols, while \method{} processes videos sequentially with bounded memory. Nevertheless, even under this stricter streaming setting, \method{} achieves stronger overall performance than most offline reference models, including \texttt{GPT-4o}, \texttt{Claude-3.5-Sonnet}, and all reported open-source offline VideoLLMs. The only offline reference with a higher overall score is \texttt{Gemini-1.5-Pro} ($67.1$), while \method{} achieves a comparable score of $66.2$.

Similarly, Table~\ref{tab:ovobench} shows that \method{} also performs strongly on OVO-Bench. Among online/streaming video methods, \method{} achieves the best overall score of $61.9$, substantially outperforming Flash-VStream, Dispider, and TimeChat-Online. Compared with TimeChat-Online, the strongest prior online baseline in the table, \method{} improves the overall score by $15.2$ points. \method{} achieves $75.5$ on Real-Time Visual Perception and $61.5$ on Backward Tracing, indicating that its streaming memory and retrieval mechanism help with both current-scene understanding and historical evidence recall. Forward Active Responding remains more challenging: \method{} obtains $48.5$, which still outperforms prior online/streaming methods but leaves room for improvement in fine-grained future evidence detection and answer timing. As with StreamingBench, offline proprietary and open-source models in OVO-Bench should be interpreted as contextual references rather than strictly comparable baselines. Even so, \method{} outperforms \texttt{GPT-4o} and all reported open-source offline VideoLLMs overall, and is only slightly below \texttt{Gemini-1.5-Pro}.

Overall, the results on StreamingBench and OVO-Bench show that \method{} generalizes beyond \benchmarkLV{} to existing streaming video benchmarks. Under comparable streaming evaluation, \method{} consistently achieves the best overall performance among prior online/streaming video methods on both benchmarks. Although offline proprietary and open-source VideoLLMs are not strictly comparable, \method{} remains competitive even under the stricter streaming setting. These results support our main claim that planner-guided agentic reasoning is a promising direction for streaming video understanding. At the same time, the remaining gaps on Omni-Source Understanding and Forward Active Responding suggest that richer multimodal memory and more reliable future-evidence detection remain important directions for future work.

\section{Compute Resources}
\label{app:compute}

All experiments reported in this paper are inference-only; we do not train or fine-tune any model. For PIVOT and the Gemini baseline, inference is performed through hosted multimodal model APIs. We profile the complete PIVOT pipeline, including streaming memory maintenance and all question processing calls. Table~\ref{tab:compute} reports average per-video usage.

\begin{table}[htbp]
\centering
\small
\caption{Average per-video API usage, cost, and throughput of PIVOT.
The real-time factor is computed as video duration divided by wall-clock processing time for each video and then averaged over videos.}
\label{tab:compute}
\begin{tabular}{lr}
\toprule
Quantity & Average per video \\
\midrule
API calls & 491.2 \\
Input tokens & 8.0M \\
Output tokens & 73K \\
API cost & \$2.26 \\
Wall-clock processing time & 1,343.1 s \\
Real-time processing factor & $3.19\times$ \\
\bottomrule
\end{tabular}
\end{table}

The real-time processing factor is 3.19, which is far more than 1. While for 32-second chunks, the 25th, 50th, 75th, and 90th percentiles of end-to-end wall-clock latency are 5.79, 7.39, 11.19, and 19.95 seconds, respectively; 96.7\% of chunks finish within 32 seconds. The maximum is 276.74 seconds; manual inspection attributes such extreme outliers primarily to transient API-side failures followed by repeated retries. These measurements support average-throughput real-time feasibility.

\section{Sensitivity Analysis}
\label{app:sensitivity}

Table~\ref{tab:sensitivity} reports memory-budget and chunk-size sweeps.
Both accuracy and ARS generally improve with a larger memory budget. Performance rises steeply up to 50K and then largely saturates: increasing the budget from 50K to 100K yields only +1.2 accuracy points and +0.004 ARS. This supports 50K as a reasonable operating point rather than an arbitrary choice. Across chunk sizes 8/16/32, accuracy remains within 55.2--56.6\%, whereas ARS decreases substantially as the chunk size grows. This is expected because questions are reassessed at chunk boundaries, so larger chunks introduce greater inherent response latency even when answer accuracy remains similar.

\begin{table}[htbp]
\centering
\small
\caption{Sensitivity to the retained-memory budget (top) and chunk size (bottom). Higher accuracy and ARS are better.}
\label{tab:sensitivity}
\begin{tabular}{lrrrr}
\toprule
Memory budget & 5K & 20K & 50K & 100K \\
\midrule
Accuracy (\%) & 43.2 & 51.4 & 56.6 & 57.8 \\
ARS & 0.409 & 0.525 & 0.574 & 0.578 \\
\bottomrule
\end{tabular}
\par\medskip
\begin{tabular}{lrrr}
\toprule
Chunk size & 8 & 16 & 32 \\
\midrule
Accuracy (\%) & 56.1 & 56.6 & 55.2 \\
ARS & 0.612 & 0.574 & 0.497 \\
\bottomrule
\end{tabular}
\end{table}

\end{document}